%% file: main.tex
\documentclass[11pt]{article}

\usepackage[preprint]{acl}

\usepackage{times}
\usepackage{latexsym}
\usepackage[T1]{fontenc}
\usepackage[utf8]{inputenc}
\usepackage{microtype}
\usepackage{inconsolata}
\usepackage{graphicx}
\usepackage{stfloats}
\usepackage{amsmath}
\usepackage{amssymb}
\usepackage{booktabs}
\usepackage{multirow}
\usepackage{array}
\usepackage{enumitem}
\usepackage{tikz}
\usetikzlibrary{arrows.meta,calc,shapes.geometric}

\graphicspath{{figures/}}

\title{Glass-Box Your Compaction: Explaining and Controlling Agent Working Memory with Graph Edits}

\author{Bofeng Cao\textsuperscript{1,}\thanks{Equal contribution.} \quad Ruqi Yang\textsuperscript{2,}\footnotemark[1] \quad Jiatong Yan\textsuperscript{3} \quad Shixiao Liang\textsuperscript{1} \quad Li Lucy\textsuperscript{4} \quad Haotian Ma\textsuperscript{4} \\
  \textnormal{\small \textsuperscript{1}Department of Civil and Environmental Engineering \quad \textsuperscript{2}Department of Forest and Wildlife Ecology} \\
  \textnormal{\small \textsuperscript{3}Department of Physics \quad \textsuperscript{4}Department of Computer Sciences} \\
  \textnormal{\small University of Wisconsin--Madison}}

\begin{document}
\maketitle

\begin{abstract}
\input{sections/00-abstract}
\end{abstract}

\input{sections/01-introduction}
\input{sections/02-related-work}
\input{sections/03-method}
\input{sections/04-experiments}
\input{sections/05-conclusion}

\input{sections/06-limitations}

\input{sections/07-ethics}

\input{main.bbl}
\appendix
\input{sections/appendix}

\end{document}

%% file: sections/00-abstract.tex
Existing context compaction methods for agents remove or reorganize interaction histories to reduce computational cost while preserving task success as far as possible. However, these methods are primarily evaluated by context length and task success rates, without explicitly describing information retention, removal, and merging. This limits our ability to explain compaction outcomes and control information selection. We represent histories as graphs to control compaction and trace what different methods retain, remove, merge, or rewrite. A risk model trained on teacher-selected edits chooses which nodes to delete or merge at each step. Varying the stopping point lets us compare cost and task success across memory-retention ratios. In our pilot, summarization produced shorter working memories than observation masking. On 38 matched BFCL test questions, learned graph-editing policies used 33\%--39\% fewer cumulative executor tokens than the full-history baseline (Identity). The object-centric policy matched Identity's 25 successes, and the state-centric policy achieved 27.

%% file: sections/01-introduction.tex
\section{Introduction}
\label{sec:introduction}

\begin{figure*}[!t]
  \centering
  \includegraphics[width=0.76\textwidth,trim=0bp 8bp 24bp 13bp,clip]{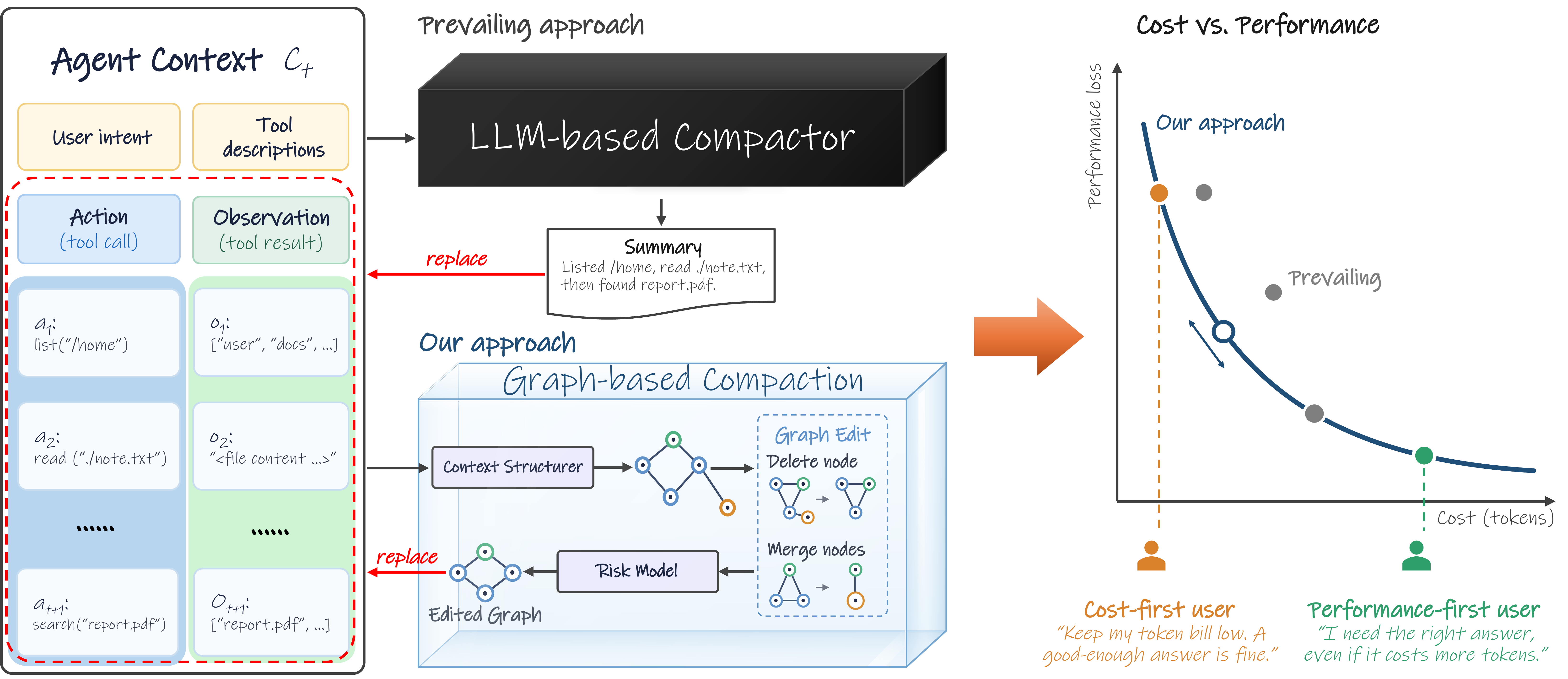}
  \caption{Graph-based context compaction and selectable cost--success operating points. The curve is schematic.}
  \label{fig:overview}
\end{figure*}

Agent harnesses enable large language models (LLMs) to interact with external environments and perform multi-step tasks by executing tool calls and returning observations \citep{wang2024voyager,yang2024sweagent,wang2025openhands,yao2023react}. However, the interaction histories accumulated during task execution increase inference costs and make relevant information harder to use effectively \citep{levy2024same,shi2023distracted}. Larger context windows do not eliminate this problem, as model performance remains sensitive to the position of relevant information \citep{liu2024lost}.

Working-context compaction addresses this problem by removing historical information or reorganizing it into a more compact representation, reducing inference cost while preserving as much of the agent's task-execution ability as possible. A simple approach is observation masking: it directly removes older tool outputs while retaining tool-call records \citep{lindenbauer2025complexity}. Another class of methods uses LLMs to generate summaries, reorganizing historical information into a more compact context \citep{wu2025resum}. For example, Agent Context Optimization (ACON) further optimizes the compression guidelines used to generate summaries of tool outputs and interaction histories \citep{kang2026acon}. However, these methods are typically evaluated by the resulting context length and task success rates, without explicitly describing how information is retained, removed, or merged during compaction. This lack of transparency leaves an explanatory gap, making it difficult to understand why information selection helps or harms subsequent task execution and to control that selection.

Graphs make information and its dependencies explicit and addressable. Building on graph-based memory designs for LLM agents \citep{chhikara2025mem0,rasmussen2025zep,anokhin2025arigraph}, we introduce graphs as an intermediate representation for context compaction (Figure~\ref{fig:overview}). We convert interaction histories into graphs and compact them through recorded node deletions and merges, making information changes traceable. A teacher policy, which we call an Oracle, provides editing trajectories from which a risk model learns to rank candidate edits. Applying edits step by step and stopping at different points produces working memories at different memory-retention ratios, enabling comparison and selection of trade-offs between computational cost and task success rates. We study object-centric, state-centric, and dependency-centric graphs; Section~\ref{sec:method} details their construction, editing operations, Oracle supervision, and risk-model training.

Graph representations also provide a common basis for analyzing other compaction methods. For ACON and observation masking, information before and after compaction can be aligned with the graph of the original history to examine what each method retains, removes, and rewrites, and how these choices relate to subsequent tool calls and task outcomes.

We evaluate the framework on multi-turn tool-use tasks from the Berkeley Function Calling Leaderboard (BFCL) \citep{patil2025bfcl}. Within each fixed-point comparison, conditions continue from a shared execution prefix and environment state to evaluate the effect of the memory representation. The separate rule-supervised study has additional protocol differences, described in Appendix~\ref{sec:appendix-editing-results}. We report achieved memory-retention ratios rather than requested budgets, and measure task completion, subsequent tool use, and editing overhead.

Our contributions are as follows:
\begin{itemize}[nosep,leftmargin=*,topsep=2pt]
  \item We formulate context compaction as explicit, traceable graph editing to control trade-offs between computational cost and task success rates.
  \item We train risk models to learn Oracle preferences over editing operations, enabling stepwise graph editing.
  \item We provide a framework for comparing computational cost and task success rates, with edit records for analyzing information retention, removal, and merging.
\end{itemize}

%% file: sections/02-related-work.tex
\section{Related Work}
\label{sec:related-work}

\paragraph{Context compaction.}
A bounded context window is one of the basic constraints faced by large language models \citep{brown2020gpt3}. As chain-of-thought prompting and in-context learning came into wide use, input sequences grew steadily longer, and context compression gradually developed into a research direction of its own. Early work addresses context limits by selecting information from static inputs or managing external memory \citep{li2023selective,jiang2023llmlingua,packer2023memgpt,pan2024llmlingua2}.

An agent's interaction history accumulates throughout task execution; context compaction must therefore preserve information needed for subsequent actions, rather than merely shorten the input \citep{yao2023react}. Observation masking replaces older tool outputs based on temporal position, offering low overhead and predictable behavior but not distinguishing content by its value for subsequent tasks \citep{lindenbauer2025complexity}. To address this limitation of removing information solely by temporal position, LLM-based summarization uses task semantics to select and consolidate historical content; research on periodic summarization, subtrajectory folding, and compression-guideline optimization seeks to retain information useful for subsequent actions \citep{wu2025resum,sun2025contextfolding,ye2025agentfold,kang2026acon}. Practical harnesses also adopt these mechanisms: SWE-agent collapses older tool observations \citep{yang2024sweagent}, while OpenHands, Claude Code, and Codex use summaries to manage history, leaving specific information choices to the model \citep{openhands2026condenser,anthropic2026claudecode,openai2026codex}.

However, context length and task success rates measure only the outcomes of this information selection, rather than revealing the process or its effects on subsequent execution, motivating an explicit representation of information changes during compaction to support explanation, evaluation, and control.

\paragraph{Graph-based memory.}
Graphs offer a structured way to organize information and model relations in language-model memory. Early work concentrated on retrieval-augmented generation (RAG): methods such as GraphRAG and HippoRAG build and retrieve over knowledge graphs that explicitly model the entities in a corpus and their associations, supporting global information integration and multi-hop reasoning that conventional chunk-based retrieval handles poorly \citep{edge2024graphrag,gutierrez2024hipporag,peng2024graphragsurvey}. As the focus has extended from static knowledge bases to dynamic interactive environments, graphs have increasingly been used to represent the memory that an agent accumulates during task execution.

Related work adopts different perspectives on graph organization: object-centric representations emphasize entities and their relations \citep{chhikara2025mem0,rasmussen2025zep,anokhin2025arigraph}, state-centric representations emphasize states and their transitions \citep{wu2024stateflow}, and dependency-centric representations emphasize dependencies among pieces of history \citep{wu2026contextweaver,qian2026memobrain}.

These perspectives highlight different information relations, using entities, states, and dependencies in graphs to organize memory and graph operations to support information retrieval and subsequent decisions. The evolution of a graph through editing can also explicitly reveal how information is retained, removed, and merged, a capability that remains underused in context compaction. We use this capability to extend the role of graphs from organizing memory to analyzing and controlling compaction, using executable, traceable edits to evaluate information selection and learn compaction decisions. Because the suitability of the three representations for context compaction requires empirical comparison, we retain all three in our framework and treat representation choice as an empirical question.

%% file: sections/03-method.tex
\section{Method}
\label{sec:method}

\subsection{From Interaction History to Graphs}
\label{sec:graph-conversion}

At a compaction point, we convert the interaction history $H_t$ into a graph:
\begin{equation}
  G=\Phi(H_t)=(V,E,R).
  \label{eq:graph}
\end{equation}
The history contains user requests, assistant messages, tool calls, and their returns. Typed nodes $V$ store this information, edges $E$ describe its relations, and roots $R\subseteq V$ identify the current task context. Conversion is deterministic, uses only visible history, and preserves its information. The system prompt, tool definitions, and current user request, denoted $\bar C_t$, remain unchanged; the serialized graph replaces the history for continued execution.

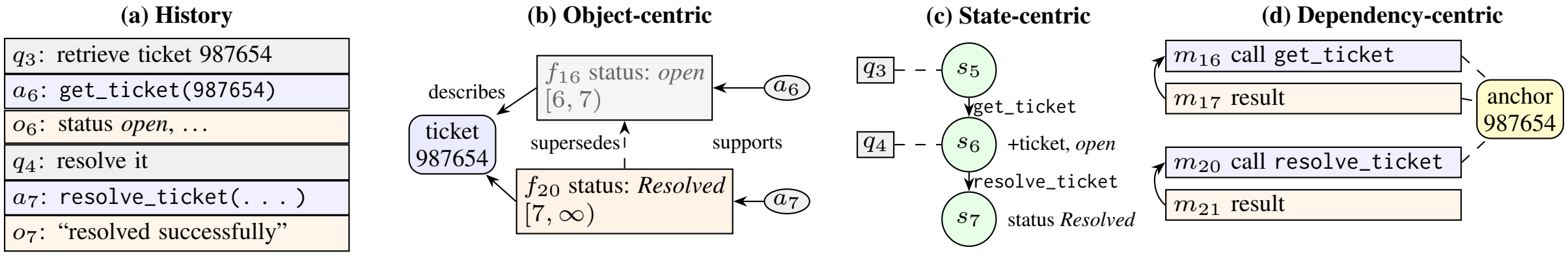
\begin{figure*}[!tbp]
  \centering
  \scriptsize
  \begin{tikzpicture}[y=0.72cm,
      box/.style={draw, inner sep=2pt, minimum width=3.5cm, align=left, text width=3.35cm},
      req/.style={box, fill=gray!12},
      call/.style={box, fill=blue!6},
      res/.style={box, fill=orange!8},
      obj/.style={draw, rounded corners, fill=blue!8, inner sep=2pt, align=center},
      fact/.style={draw, fill=orange!10, inner sep=2pt, align=left},
      old/.style={fact, fill=gray!8, text=black!60},
      ev/.style={draw, ellipse, fill=gray!12, inner sep=0.5pt},
      st/.style={draw, circle, fill=green!10, inner sep=0.5pt, minimum size=5.5mm},
      sreq/.style={draw, fill=gray!12, inner sep=1.5pt},
      rec/.style={draw, inner sep=1.5pt, minimum width=3.0cm, align=left, text width=2.85cm},
      anc/.style={draw, rounded corners, fill=yellow!25, inner sep=2pt, align=center},
      rel/.style={-{Stealth[length=1.4mm]}},
      lab/.style={font=\tiny, inner sep=1pt},
      ttl/.style={font=\scriptsize\bfseries}]
    \node[ttl] at (1.75,0.55) {(a) History};
    \node[req]  at (1.75, 0.0) {$q_3$: retrieve ticket 987654};
    \node[call] at (1.75,-0.5) {$a_6$: \texttt{get\_ticket(987654)}};
    \node[res]  at (1.75,-1.0) {$o_6$: status \emph{open}, \ldots};
    \node[req]  at (1.75,-1.5) {$q_4$: resolve it};
    \node[call] at (1.75,-2.0) {$a_7$: \texttt{resolve\_ticket(\ldots)}};
    \node[res]  at (1.75,-2.5) {$o_7$: ``resolved successfully''};
    \node[ttl] at (6.25,0.55) {(b) Object-centric};
    \node[obj] (tk) at (4.55,-1.25) {ticket\\987654};
    \node[old]  (f16) at (6.3,-0.45) {$f_{16}$ status: \emph{open}\\$[6,7)$};
    \node[fact] (f20) at (6.3,-2.05) {$f_{20}$ status: \emph{Resolved}\\$[7,\infty)$};
    \node[ev] (a6) at (7.95,-0.45) {$a_6$};
    \node[ev] (a7) at (7.95,-2.05) {$a_7$};
    \draw[rel] (f16.west) -- (tk); \draw[rel] (f20.west) -- (tk);
    \node[lab] at (4.7,-0.5) {describes};
    \draw[rel] (a6) -- (f16); \draw[rel] (a7) -- (f20);
    \node[lab] at (7.55,-1.25) {supports};
    \draw[rel, dashed] (f20.north) -- node[lab, left] {supersedes} (f16.south);
    \node[ttl] at (10.2,0.55) {(c) State-centric};
    \node[st] (s5) at (9.8,-0.2) {$s_5$};
    \node[st] (s6) at (9.8,-1.25) {$s_6$};
    \node[st] (s7) at (9.8,-2.3) {$s_7$};
    \draw[rel] (s5) -- node[lab, right] {\texttt{get\_ticket}} (s6);
    \draw[rel] (s6) -- node[lab, right] {\texttt{resolve\_ticket}} (s7);
    \node[sreq] (r3) at (8.85,-0.2) {$q_3$}; \draw[dashed] (r3) -- (s5);
    \node[sreq] (r4) at (8.85,-1.25) {$q_4$}; \draw[dashed] (r4) -- (s6);
    \node[lab, anchor=west] at (10.15,-1.25) {+ticket, \emph{open}};
    \node[lab, anchor=west] at (10.15,-2.3) {status \emph{Resolved}};
    \node[ttl] at (14.0,0.55) {(d) Dependency-centric};
    \node[rec, fill=blue!6]   (e16) at (13.3, 0.0) {$m_{16}$ call \texttt{get\_ticket}};
    \node[rec, fill=orange!8] (e17) at (13.3,-0.6) {$m_{17}$ result};
    \node[rec, fill=blue!6]   (e20) at (13.3,-1.5) {$m_{20}$ call \texttt{resolve\_ticket}};
    \node[rec, fill=orange!8] (e21) at (13.3,-2.1) {$m_{21}$ result};
    \draw[rel] (e17.west) to[bend left=50] (e16.west);
    \draw[rel] (e21.west) to[bend left=50] (e20.west);
    \node[anc] (j) at (15.4,-0.75) {anchor\\987654};
    \draw[dashed] (e16.east) -- (j); \draw[dashed] (e17.east) -- (j); \draw[dashed] (e20.east) -- (j);
  \end{tikzpicture}
  \caption{One ticket history (a) represented as object-, state-, and dependency-centric graphs (b--d). Grey denotes a retired fact. Full example: Appendix~\ref{sec:appendix-example}.}
  \label{fig:conversion}
\end{figure*}

We use three representations (Figure~\ref{fig:conversion}; Appendix~\ref{sec:appendix-example}, Table~\ref{tab:graphs}), abbreviated as Object, State, and Dependency. Appendix~\ref{sec:appendix-example} provides a complete example, and Appendix~\ref{sec:appendix-graph-details} gives update rules and encoding details.

\paragraph{Object-Centric Representation}
\label{sec:object-graph}

Nodes represent objects, facts about their properties, and tool-execution events. Each call and return creates an event linked to the objects it concerns and the facts it supports. As observed properties change, new facts supersede earlier versions, preserving both their values and sources.

\paragraph{State-Centric Representation}
\label{sec:state-graph}

Nodes represent snapshots of observed state; tool-transition edges record calls, arguments, returns, and execution status. Starting from an empty observed state, each completed tool exchange updates the preceding snapshot. User requests link to the snapshots at which they were issued.

\paragraph{Dependency-Centric Representation}
\label{sec:dependency-graph}

Nodes represent messages, structured records, and identifiers. Each tool return links to its call, parsed records link to their source messages, and shared identifier anchors connect records across exchanges. The graph records provenance and reuse directly from visible history, without interpreting changes to environment state.

\subsection{Graph Editing}
\label{sec:graph-editing}

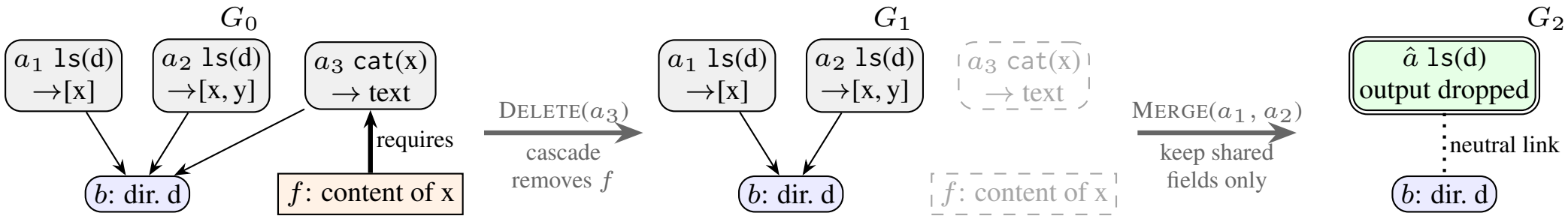
\begin{figure*}[!tbp]
  \centering
  \scriptsize
  \begin{tikzpicture}[y=0.72cm,
      ev/.style={draw, rounded corners=4pt, fill=gray!12, inner sep=2pt, align=center},
      obj/.style={draw, rounded corners, fill=blue!8, inner sep=2pt},
      fact/.style={draw, fill=orange!10, inner sep=2pt},
      agg/.style={draw, double, rounded corners=4pt, fill=green!10, inner sep=2pt, align=center},
      gone/.style={draw=black!35, dashed, text=black!35, fill=white},
      rel/.style={-{Stealth[length=1.4mm]}},
      reqd/.style={-{Stealth[length=1.6mm]}, very thick},
      link/.style={dotted, thick},
      lab/.style={font=\tiny, inner sep=1pt},
      ttl/.style={font=\scriptsize\bfseries},
      stp/.style={-{Stealth[length=2.5mm]}, line width=1.2pt, black!60}]
    \begin{scope}
      \node[ttl] at (2.0,0.7) {$G_0$};
      \node[ev] (a1) at (0.45,0) {$a_1$ \texttt{ls}(d)\\$\to$[x]};
      \node[ev] (a2) at (1.75,0) {$a_2$ \texttt{ls}(d)\\$\to$[x,\,y]};
      \node[ev] (a3) at (3.15,0) {$a_3$ \texttt{cat}(x)\\$\to$ text};
      \node[fact] (f) at (3.15,-1.45) {$f$: content of x};
      \node[obj] (o) at (1.1,-1.45) {$b$: dir.\ d};
      \draw[rel] (a1) -- (o); \draw[rel] (a2) -- (o); \draw[rel] (a3) -- (o);
      \draw[reqd] (f) -- node[lab, right] {requires} (a3);
    \end{scope}
    \draw[stp] (4.15,-0.7) -- node[lab, above=1pt, align=center] {\textsc{Delete}($a_3$)} node[lab, below=1pt, align=center] {cascade\\removes $f$} (5.55,-0.7);
    \begin{scope}[xshift=5.75cm]
      \node[ttl] at (2.0,0.7) {$G_1$};
      \node[ev] (b1) at (0.45,0) {$a_1$ \texttt{ls}(d)\\$\to$[x]};
      \node[ev] (b2) at (1.75,0) {$a_2$ \texttt{ls}(d)\\$\to$[x,\,y]};
      \node[ev, gone] (b3) at (3.15,0) {$a_3$ \texttt{cat}(x)\\$\to$ text};
      \node[fact, gone] (bf) at (3.15,-1.45) {$f$: content of x};
      \node[obj] (bo) at (1.1,-1.45) {$b$: dir.\ d};
      \draw[rel] (b1) -- (bo); \draw[rel] (b2) -- (bo);
    \end{scope}
    \draw[stp] (9.9,-0.7) -- node[lab, above=1pt, align=center] {\textsc{Merge}($a_1,a_2$)} node[lab, below=1pt, align=center] {keep shared\\fields only} (11.3,-0.7);
    \begin{scope}[xshift=11.5cm]
      \node[ttl] at (2.0,0.7) {$G_2$};
      \node[agg] (m) at (1.1,0) {$\hat a$ \texttt{ls}(d)\\output dropped};
      \node[obj] (co) at (1.1,-1.45) {$b$: dir.\ d};
      \draw[link] (m) -- node[lab, right] {neutral link} (co);
    \end{scope}
  \end{tikzpicture}
  \caption{Deletion and merge examples; thick arrows mark required dependencies. Full changes: Appendix~\ref{sec:appendix-edit-example}.}
  \label{fig:edits}
\end{figure*}

An edit $e$ maps $G$ to $e(G)$, producing a compaction trace:
\begin{equation}
  G_0\xrightarrow{e_1}G_1\xrightarrow{e_2}\cdots\xrightarrow{e_N}G_N.
  \label{eq:trace}
\end{equation}
Nodes have types $\kappa(v)$ and attributes $\phi(v)$. Let $P$ be the protected user-request nodes; $(u,r,w)\in E_{\mathrm{req}}$ means that $u$ requires $w$. We formalize the pilot's node edits below (Figure~\ref{fig:edits}); the rule-supervised study additionally uses field projection and rule-based consolidation (Appendix~\ref{sec:appendix-editing-results}).

\paragraph{Deletion.}
For $v\in V$, let $D_v$ include $v$ and every node that transitively requires it:
\begin{equation}
\begin{aligned}
 D_v &= \{v\}\cup\{u:u\xrightarrow{E_{\mathrm{req}}^{*}}v\},\\
 \textsc{Delete}(v)(G)&=G[V\setminus D_v],\\
 \text{legal} &\iff D_v\cap P=\varnothing.
\end{aligned}
\label{eq:delete}
\end{equation}
Here $G[\cdot]$ retains only the indicated nodes, their internal edges, and surviving roots. Thus deletion cascades without creating bypass edges. In Figure~\ref{fig:edits}, $D_{a_3}=\{a_3,f\}$ because $f$ requires $a_3$; neither node is protected, so deletion is legal.

\paragraph{Merge.}
For distinct existing nodes $S=\{v_1,v_2\}$, merging creates a fresh aggregate $\hat v$ with only shared, type-exact attributes:
\begin{equation}
\begin{aligned}
 \phi(\hat v)=\bigl\{(p,x):{}&p\notin F,\\
 &\phi(v_1)[p]=\phi(v_2)[p]=x\bigr\}.
\end{aligned}
 \label{eq:merge-fields}
\end{equation}
where $F$ contains fields asserting status, success, or current validity. Legality requires
\begin{equation}
\begin{aligned}
 &\kappa(v_1)=\kappa(v_2),\quad S\cap P=\varnothing,\\
 &\nexists (u,r,w)\in E_{\mathrm{req}}:\ u\notin S,\ w\in S.
\end{aligned}
\label{eq:merge-legal}
\end{equation}
Internal edges disappear; external edges become neutral, nondependency links to $\hat v$, and roots are redirected accordingly. The aggregate records common content, not entity identity. In Figure~\ref{fig:edits}, the unprotected events $a_1,a_2$ have no external required dependents, so their legal merge retains \texttt{ls}(d) but discards the differing returns.

\paragraph{Candidate edits.}
Let $\mathcal D(G)$ contain legal deletions and $\mathcal M(G)$ legal merges of consecutive nodes within each type with at least one shared admissible attribute. With candidate budget $K$ and serialized token length $L(G)=|M(G)|$, we construct
\begin{equation}
\begin{aligned}
 \mathcal A(G)&=\{e\in\mathcal D(G)\cup\mathcal M(G):\\
 &\hspace{3.6em}L(e(G))<L(G)\},\\
 \mathcal C(G)&=\{\textsc{Stop}\}\cup
 \operatorname{Select}_{K-1}(\mathcal A(G)).
\end{aligned}
\label{eq:candidates}
\end{equation}
$\operatorname{Select}_{K-1}$ deterministically samples at most $K-1$ edits across history and removes duplicate resulting graphs. $\textsc{Stop}$ ends editing; each applied edit logs its parameters, removed nodes and edges, and before/after sizes.

The memory-retention ratio is
\begin{equation}
 \rho(G_n)=\frac{|M(G_n)|}{|H_t^{\mathrm{tool}}|},
 \label{eq:retention}
\end{equation}
where $M(G_n)$ includes the graph, encoding legend, and embedded user requests; $H_t^{\mathrm{tool}}$ contains the original calls and observations. Fixed prompts and tool definitions are excluded; this is not the fraction of graph tokens removed.

\input{figures/oracle-risk-pipeline}

\subsection{Oracle Editing Trajectories}
\label{sec:oracle}

Figure~\ref{fig:oracle-risk-pipeline}(a) follows the collection process from the compaction point to an editing trajectory. From $G_{n-1}$, we construct $\mathcal C(G_{n-1})$ and ask an Oracle to select one candidate. In the fixed-point pilot, this teacher is a strong language model that receives the visible context $\bar C_t$, the graph, candidate edit summaries, the target $\rho^*$, and privileged future requests and reference trajectories \citep{vapnik2009lupi,chen2020cheating}. It prioritizes information needed for task completion, then memory reduction. The complementary rule-supervised study uses domain-specific teachers that choose from the visible history without future information.

The selected candidate ID passes to the figure's \emph{Apply edit} stage: deterministic code executes the operation, rather than asking the Oracle to rewrite the graph. Thus, future information can guide selection but cannot enter memory. Repeating this step produces the trace in Equation~\ref{eq:trace}, ending at \textsc{Stop}, the retention target within collection tolerance, or the decision limit. Candidate sets and selections provide supervision; written rationales are retained only for auditing. Appendix~\ref{sec:appendix-oracle} specifies the prompts and collection settings.

The figure's \emph{Resume task} pass gate is an extension, not used in the completed collection; its GPT 6.2 Astra label is illustrative. Our collected labels reflect the actual teacher's choices, without per-edit rollout filtering, so they do not certify preserved task success.

\subsection{Risk Model}
\label{sec:risk-model}

Figure~\ref{fig:oracle-risk-pipeline}(b) turns each visited graph and its candidates into training examples. For a decision $d$, the selected edit $e_d^*$ receives label 1 and the remaining candidates $N_d=\mathcal C(G)\setminus\{e_d^*\}$ receive label 0. The risk model predicts this preference using only visible information:
\begin{equation}
 r_\theta(e)=f_\theta\!\left(x(\bar C_t,G,e)\right)\in\mathbb R.
 \label{eq:risk-score}
\end{equation}
Here $f_\theta$ is a language model with a scalar scoring head. Following the input blocks in Figure~\ref{fig:oracle-risk-pipeline}(b), the pilot uses $x=(\bar C_t,G,e,e(G),\rho^*)$; the rule-supervised variant uses graph memory, the current native interaction, and the operation, without an explicit edited graph or retention target. Neither input includes future information or Oracle rationales. Higher scores indicate stronger predicted Oracle preference, not a calibrated task-success probability or its change.

\paragraph{Training.}
We train one model per graph representation, updating low-rank adaptation (LoRA) parameters and the scoring head while freezing the backbone, as shown in Figure~\ref{fig:oracle-risk-pipeline}(b). The displayed score is $\sigma(r_\theta(e))$, with logistic function $\sigma$. Balanced binary cross-entropy (BCE) gives the selected edit and the negative set equal weight:
\begin{equation}
 \begin{split}
 \mathcal L_d={}&-\tfrac12\log\sigma\bigl(r_\theta(e_d^*)\bigr)\\
 &-\tfrac{1}{2|N_d|}\sum_{e\in N_d}\log\Bigl(1-\sigma\bigl(r_\theta(e)\bigr)\Bigr).
 \end{split}
 \label{eq:risk-loss}
\end{equation}
The illustrated protocol selects checkpoints by held-out Oracle agreement; the completed first-pass and rule-supervised runs instead use fixed final checkpoints (Section~\ref{sec:exp-learning}; Appendix~\ref{sec:appendix-editing-results}).

\paragraph{Inference.}
The trained model replaces the Oracle in Figure~\ref{fig:oracle-risk-pipeline}(a), choosing
\begin{equation}
 \hat e_n=\arg\max_{e\in\mathcal C(G_{n-1})}r_\theta(e)
 \label{eq:risk-choice}
\end{equation}
and applying it until \textsc{Stop} or a configured stopping limit. For fixed-point evaluation at retention $\rho$, we select the visited graph whose ratio is closest to $\rho$ and measure task success by continuation. This yields discrete operating points; applying the same selection to the strong-model Oracle's path provides a privileged reference.

%% file: figures/oracle-risk-pipeline.tex
\begin{figure*}[!tbp]
  \centering
  \includegraphics[width=0.76\textwidth,trim=26bp 17bp 0bp 26bp,clip]{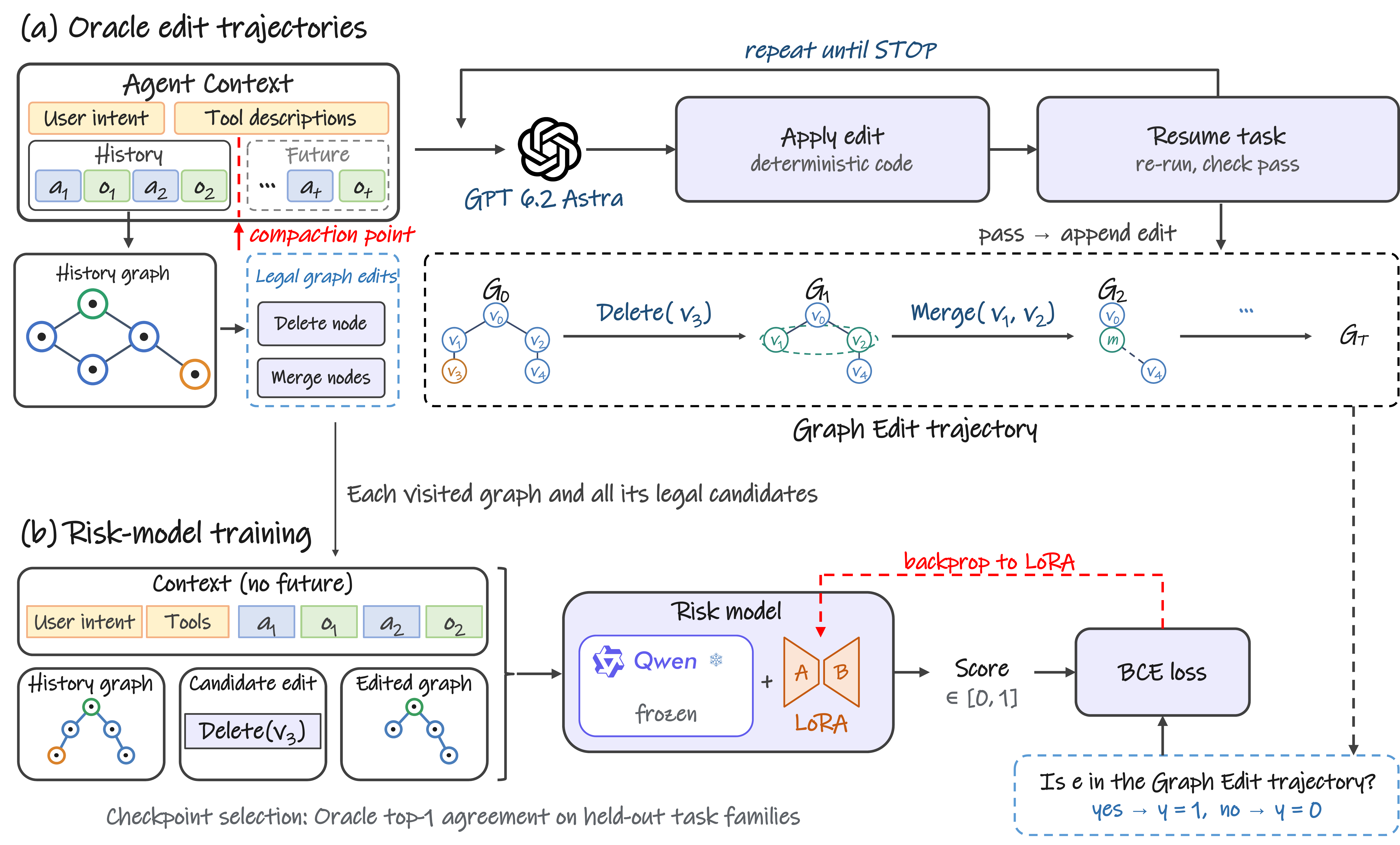}
  \caption{Oracle trajectory collection (a) and risk-model training (b). The illustrated rollout-verification extension is distinguished from completed experiments in Section~\ref{sec:oracle}.}
  \label{fig:oracle-risk-pipeline}
\end{figure*}

%% file: sections/04-experiments.tex
\section{Experiments}
\label{sec:experiments}

\subsection{Experimental Setup}
\label{sec:exp-setup}

\paragraph{Agent.}
The executor runs in a minimal tool-calling loop, with tool outputs appended to its interaction history as observations. Appendix~\ref{sec:appendix-agent-point} illustrates the loop and a compaction point with a recorded trajectory.

\paragraph{Compaction point.}
For the representation-validation experiments in Section~\ref{sec:exp-conversion}, when the working history, excluding the system prompt and tool definitions, first exceeds 1,000 tokens, it is replaced once by the serialized graph; later interactions are appended normally. The editing pilot in Section~\ref{sec:exp-tradeoff} instead uses the archived late-trajectory compaction points described there.

\paragraph{Benchmarks and models.}
We evaluate on BFCL multi-turn tasks \citep{patil2025bfcl}. On BFCL, Qwen3.8-27B and Muse-Glimmer-30B run locally on 50 task families with three seeds, and GPT-4.1 runs on a separate set of 200 task conditions. The rule-supervised study uses 200 BFCL task families across four domains, split into 120 training, 40 validation, and 40 test families. During task execution, the learned policy repeatedly edits the history of completed turns while preserving the current turn's native interaction. We report results on the common
38-question test subset, with cohort details in Appendix~\ref{sec:appendix-editing-results}.

\paragraph{Metrics.}
\emph{Identity} is the baseline that retains the original interaction history. We report official whole-task success. The fixed-point studies measure input tokens per request after compaction; the rule-supervised study measures cumulative executor input and output over whole tasks. The representation-validation study uses paired family-bootstrap 95\% intervals (Appendix~\ref{sec:appendix-ci}).

\subsection{Validation of Graph Representation}
\label{sec:exp-conversion}

Before studying graph editing, we first verify whether graph conversion fully preserves the original interaction history and maintains the agent's ability to carry out the task. We run paired experiments on BFCL multi-turn tasks: when the working history first exceeds 1,000 tokens, the task is continued from the same execution prefix and environment state with either the original history or an unedited graph. The experiments cover three models: Qwen3.8-27B, Muse-Glimmer-30B, and GPT-4.1.

\paragraph{Information integrity.}
We reconstructed 1,505 serialized object- and state-centric graphs, and every one exactly recovers the original visible interaction history and its message order (Appendix~\ref{sec:appendix-audit}). An integrity audit of the dependency-centric graph likewise confirms that all visible messages and their fields are retained. On the evaluated samples, graph conversion itself therefore causes no loss of information.

\begin{table}[htbp]
  \centering
  \small
  \setlength{\tabcolsep}{3pt}
  \renewcommand{\arraystretch}{0.9}
  \begin{tabular}{@{}lcccc@{}}
    \toprule
    \textbf{Model} & \textbf{Identity} & \textbf{Object} & \textbf{State} & \textbf{Dependency} \\
    \midrule
    \multicolumn{5}{@{}l}{\emph{All triggered prefixes}} \\
    Qwen            & 41.0 & 42.2 & 40.3 & -- \\
    Muse            & 38.1 & 37.2 & 39.0 & -- \\
    GPT-4.1          & 26.3 & 28.0 & --   & 28.8 \\
    \midrule
    \multicolumn{5}{@{}l}{\emph{Mixed-tool prefixes}} \\
    Qwen            & 60.5 & 51.9 & 48.1$^{\dagger}$ & -- \\
    Muse            & 49.5 & 50.5 & 54.7 & -- \\
    \midrule
    \multicolumn{5}{@{}l}{\emph{Mixed-tool prefixes, rerun}} \\
    Qwen            & 58.0 & 51.9 & 48.1$^{\dagger}$ & -- \\
    Muse            & 47.4 & 54.7$^{\dagger}$ & 54.7$^{\dagger}$ & -- \\
    \midrule
    \multicolumn{5}{@{}l}{\emph{Conversion after the first turn}} \\
    Qwen            & 69.2 & 65.4 & 53.8 & -- \\
    \bottomrule
  \end{tabular}
  \caption{BFCL task success (\%) before editing. $^{\dagger}$: the paired 95\% family-bootstrap interval excludes zero; --: not evaluated. Cohorts and protocols: Appendix~\ref{sec:appendix-ci}.}
  \label{tab:conversion}
\end{table}

\paragraph{Task performance.}
As Table~\ref{tab:conversion} shows, over all triggered prefixes, conversion changes the task success rate by about 2.5 percentage points or less, and the bootstrap 95\% confidence intervals of all paired differences contain zero; the same holds when the graphs are serialized in another lossless format (Appendix~\ref{sec:appendix-ci}). On the mixed-tool subgroup, however, the effect depends on the model: Qwen's success drops with both graphs, significantly with the state-centric graph, whereas Muse's rises, significantly in the rerun (Appendices~\ref{sec:appendix-mixed} and~\ref{sec:appendix-adaptation}). An earlier pilot that converts the history after the first user turn also shows a drop for the state-centric graph, although its interval still reaches zero. On the full cohorts, the reported paired intervals do not establish a decrease in whole-task success. This does not demonstrate equivalence or non-inferiority, and the effect is not uniform across models and histories.

These results support using graphs as an intermediate representation for context compaction. Explicitly encoding information and its relations, however, also incurs an additional representational cost: on mixed-tool tasks, unedited graphs increase input tokens by about 27--56\% (Appendix~\ref{sec:appendix-tokens}). The following experiments therefore examine whether graph editing can remove this overhead and achieve effective context compaction while maintaining task performance.

\subsection{Graph Editing: Cost, Success, and Transfer}
\label{sec:exp-tradeoff}
\label{sec:exp-learning}

\paragraph{Evaluation design.}
The fixed-point pilot comprises 1,008 officially scored continuations: 12 held-out BFCL task conditions across filesystem, vehicle, trading, and travel, with three repeats for each of 28 arms. GPT-5.1 continues from shared archived prefixes using Identity, unedited graphs, Oracle or learned edits, an ACON transferred-guideline adaptation, or observation masking. Edited paths are sampled at requested retention ratios 0.30, 0.50, and 0.80, using the nearest achieved ratio without consulting outcomes. Risk models use Qwen3-4B trained on 32 task families. Appendix~\ref{sec:appendix-pilot-details} provides execution, baseline, and training settings.

\input{tables/edit-pilot}

\paragraph{Oracle and learned editing.}
Table~\ref{tab:edit-pilot} reports task success, achieved retention, and complete-request input size. Identity succeeds in 14/36 continuations; unedited object-, state-, and dependency-centric graphs succeed in 14/36, 11/36, and 10/36. The object-centric Oracle succeeds in 15/36 at all three targets. At target 0.30, it retains 0.36 of the original tool history and uses 6,807 input tokens per request, versus 13,307 for Identity. The one-success difference does not establish a reliable improvement, and smaller requests do not imply fewer actions: this condition executes 95 tool calls, versus 83 for Identity.

The state-centric and dependency-centric Oracles succeed in 9--11/36 and 6--9/36, respectively. Learned policies achieve 12--14/36 for object-centric, 9--11/36 for state-centric, and 9--10/36 for dependency-centric graphs. Their validation agreement with Oracle choices is also uneven: only the object-centric model exceeds both uniform-choice and smallest-memory references (Appendix~\ref{sec:appendix-pilot-details}). The pilot therefore supports some useful operating points, but not reliable task preservation across all representations and learned policies.

\begin{figure*}[!tbp]
\centering
\includegraphics[width=0.78\textwidth,trim=6bp 6bp 5bp 8bp,clip]{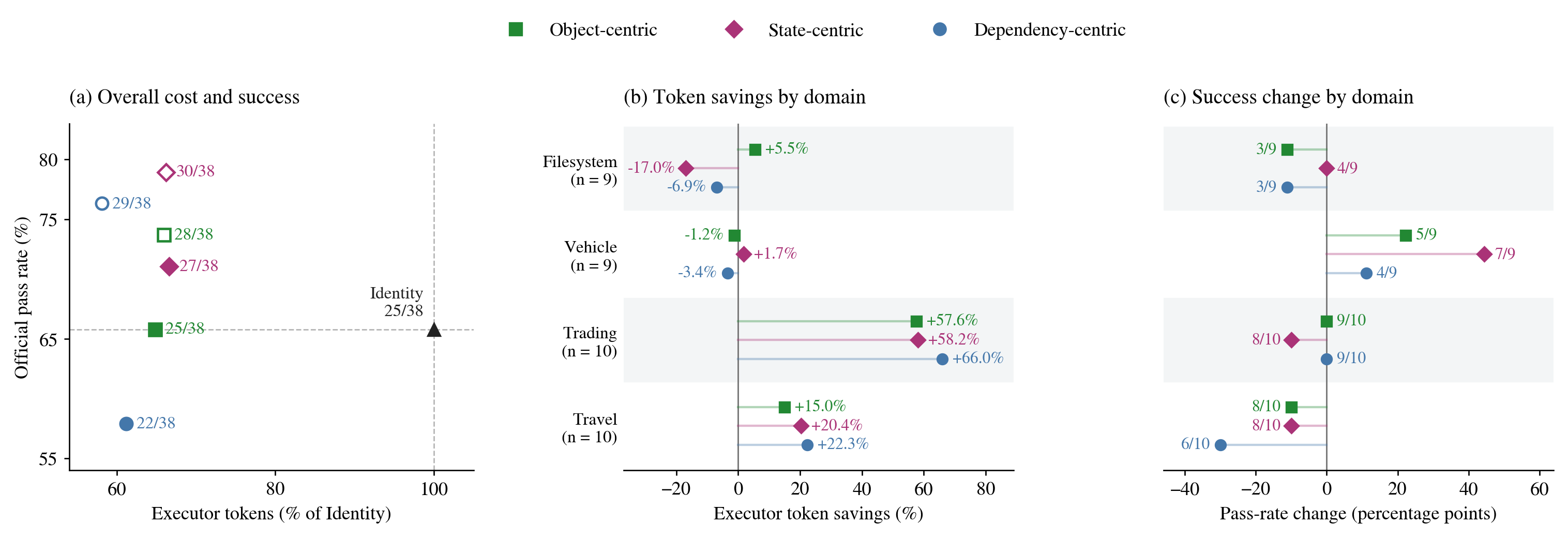}
\caption{Cost and success (a), token savings (b), and success-rate changes (c). Filled/open markers: learned/Oracle policies; triangle: Identity. Positive changes favor editing.}
\label{fig:ruqi-cost-success}
\end{figure*}

\paragraph{Larger rule-supervised study.}
A complementary completed study uses Qwen2.5-1.5B with rank-8 LoRA as the risk model and GPT-4.1 as the executor, compared with Qwen3-4B and GPT-5.1 in the fixed-point pilot. Appendix~\ref{sec:appendix-editing-results} (Table~\ref{tab:rule-supervised-matched}) compares the state- and dependency-centric risk-model policies with Identity; Figure~\ref{fig:ruqi-cost-success} presents results for all three graph representations, together with restricted Oracle references and domain-level results. Training and evaluation details are given in Appendix~\ref{sec:appendix-editing-results}.

\input{tables/compaction-case8}

Overall, the object-, state-, and dependency-centric graphs combined with risk models achieve executor token savings of 35\%, 33.4\%, and 38.8\%, respectively. The state- and object-centric policies maintain or improve the pass rate relative to Identity (Figure~\ref{fig:ruqi-cost-success}a).\par Figure~\ref{fig:ruqi-cost-success}(b--c) shows that these effects vary across domains. In Trading, the object- and dependency-centric policies both match Identity's 9/10 successful tasks while saving 57.6\% and 66.0\% of tokens, respectively. In Vehicle, the state-centric policy increases successful tasks from 3/9 to 7/9 with approximately unchanged token usage. These benefits are not universal: in Filesystem, the state-centric policy maintains 4/9 successful tasks but uses 17.0\% more tokens; in Travel, all three policies reduce token usage but complete fewer tasks successfully than Identity.

\paragraph{Scope of generalization.}
These results evaluate held-out BFCL families and compare behavior across four domains and two executor configurations; they do not establish transfer to a new benchmark. AppWorld \citep{trivedi2024appworld} trajectories are available, but no matched graph-edit continuation results are included here. Moreover, the two studies differ in supervision and execution protocol (Appendix~\ref{sec:appendix-editing-results}), so their results are not pooled or interpreted as a controlled model comparison.

\subsection{Explaining Compaction through a Case Study}
\label{sec:exp-explaining}

We audit \texttt{multi\_turn\_long\_context\_8}, the lowest-numbered filesystem condition in the test cohort, using the existing target-0.30 runs (Table~\ref{tab:compaction-case8}). At the compaction point, the user asks to post the \emph{verbatim} file differences; a later request asks for a comment. The object-centric graph makes the relevant evidence addressable: $a_1$ records \texttt{grep}, $a_2$ the exact \texttt{diff} output, and $a_3$ authentication.

The Oracle retains $a_2$ and $a_3$, whereas the learned policy removes both. Both edited memories pass all three continuations, but the learned policy requires four calls rather than two or three because it reauthenticates and recomputes the differences. This connects a specific deletion to information reacquisition: shorter memory can shift cost into additional tool use. For ACON and masking, we align their retained content with these events without treating either method as executing graph edits.

ACON omits the diff, yet its continuations recompute it and post successfully; they fail the whole task because they omit the later comment. Masking instead produces Twitter-state mismatches. These outcomes show why missing information alone does not explain task failure: analysis must also track recovery and completion of subsequent actions. The three repetitions and unequal memory sizes support a descriptive comparison, not a causal or matched-size ranking.

%% file: tables/edit-pilot.tex
\begin{table*}[!tbp]
\centering\small
\setlength{\tabcolsep}{4pt}
\renewcommand{\arraystretch}{0.9}
\begin{tabular}{@{}lrrrrrrrrr@{}}
\toprule
 & \multicolumn{3}{c}{Target 0.30} & \multicolumn{3}{c}{Target 0.50} & \multicolumn{3}{c}{Target 0.80} \\
\cmidrule(lr){2-4}\cmidrule(lr){5-7}\cmidrule(l){8-10}
Method & Success & $\rho$ & Input & Success & $\rho$ & Input & Success & $\rho$ & Input \\
\midrule
Object / Oracle & 15/36 & 0.36 & 6,807 & 15/36 & 0.58 & 9,880 & 15/36 & 0.80 & 11,805 \\
State / Oracle & 11/36 & 0.35 & 5,752 & 9/36 & 0.45 & 6,044 & 10/36 & 0.60 & 6,602 \\
Dependency / Oracle & 7/36 & 0.41 & 6,363 & 6/36 & 0.48 & 6,652 & 9/36 & 0.88 & 12,426 \\
\midrule
Object / risk v1 & 12/36 & 0.38 & 6,749 & 14/36 & 0.59 & 9,865 & 13/36 & 0.86 & 11,754 \\
State / risk v1 & 10/36 & 0.25 & 5,639 & 9/36 & 0.40 & 6,095 & 11/36 & 0.58 & 6,744 \\
Dependency / risk v1 & 9/36 & 0.87 & 9,011 & 10/36 & 0.87 & 9,064 & 9/36 & 1.10 & 13,011 \\
\midrule
ACON adaptation & 10/36 & 0.15 & 5,599 & 12/36 & 0.14 & 5,442 & 13/36 & 0.18 & 5,475 \\
Observation masking & 12/36 & 0.71 & 8,601 & 12/36 & 0.71 & 8,530 & 12/36 & 0.72 & 8,588 \\
\bottomrule
\end{tabular}
\caption{Fixed-point pilot. $\rho$: achieved history retention; Input: complete input tokens per request, averaged within then across trajectories. Risk v1: first-pass models. Only Oracles receive future information.}
\label{tab:edit-pilot}
\end{table*}

%% file: tables/compaction-case8.tex
\begin{table*}[!tbp]
\centering\small
\setlength{\tabcolsep}{4pt}
\renewcommand{\arraystretch}{0.9}
\begin{tabular}{@{}l p{0.40\textwidth} rrr@{}}
\toprule
Method & Evidence at the compaction point & $\rho$ & Calls & Success \\
\midrule
Identity & Original history, including exact diff & -- & 2 / 2 / 2 & 2/3 \\
ACON adaptation & Diff omitted; summary requests recomputation & 0.26 & 3 / 4 / 3 & 0/3 \\
Observation masking & Diff return masked; assistant statements retained & 0.90 & 1 / 3 / 1 & 0/3 \\
Object / Oracle & Exact diff ($a_2$) and authentication ($a_3$) retained & 0.73 & 2 / 3 / 3 & 3/3 \\
Object / risk model & Grep ($a_1$) retained; $a_2$ and $a_3$ removed & 0.42 & 4 / 4 / 4 & 3/3 \\
\bottomrule
\end{tabular}
\caption{Long Context 8 at target 0.30. Calls lists post-compaction executions in three repeats; $\rho$ uses 2,249 tool-history tokens as denominator. Actual memory sizes differ.}
\label{tab:compaction-case8}
\end{table*}

%% file: sections/05-conclusion.tex
\section{Conclusion and Future Work}
\label{sec:conclusion}

We present context compaction as explicit, traceable graph editing, extending evaluation beyond context length and task success rates to information selection. Risk models learn teacher-selected deletions and merges, yielding selectable operating points at different memory-retention ratios. In the evaluated configurations, summarization retains less history than observation masking, while learned graph editing reduces cumulative executor tokens and maintains or improves observed task success rates for some representations. The case study shows that deleted information may require additional tool calls to recover: shorter memory need not mean lower execution cost. Future work will use broader tasks and controlled continuations to improve edit selection.

%% file: sections/06-limitations.tex
\section*{Limitations}
Evaluation is limited to minimal agent harnesses on BFCL; transfer to agents with planning, retrieval, or external memory remains untested. BFCL tasks are shorter than the long-horizon interactions motivating compaction, so we simulate compaction points rather than evaluate naturally exhausted context windows. Risk models learn Oracle preferences, not measured changes in task success rates. The case study traces information and behavior but does not isolate the causal effects of individual edits.

%% file: sections/07-ethics.tex
\section*{Ethical Considerations}

This work involves no human subjects or personal data. All experiments run on public benchmarks whose tools are simulated in sandboxed environments, so no agent action affects real systems or users.

%% file: sections/appendix.tex
\input{sections/appendix-agent}
\input{sections/appendix-graphs}
\input{sections/appendix-oracle}
\input{sections/appendix-validation}
\input{sections/appendix-editing-results}

%% file: sections/appendix-agent.tex
\section{Example: Agent Loop and Compaction Point}
\label{sec:appendix-agent-point}

We use the recorded GPT-5.1 run of \texttt{multi\_turn\_long\_context\_8}, also analyzed in Section~\ref{sec:exp-explaining}, to illustrate the fixed-point pilot. The executor receives the available tool definitions and visible interaction history. It emits one tool call, the harness executes it and appends the return as an observation, and the executor receives the updated context. A text reply ends the current user turn; the next user request then continues the task. There is no separate planning or reflection stage, and reasoning is disabled in this run.

\begin{center}
\small
\begin{tabular}{@{}p{0.12\columnwidth}p{0.80\columnwidth}@{}}
\toprule
\textbf{Call} & \textbf{Interaction sequence (abridged)} \\
\midrule
1 & User: find lines containing ``Anomaly''.\newline
\texttt{grep} $\to$ matching lines; assistant replies. \\
2 & User: compare the two experiment logs.\newline
\texttt{diff} $\to$ file differences; assistant replies. \\
3 & User: post the verbatim differences on Twitter.\newline
\texttt{authenticate\_twitter} $\to$ authenticated. \\
\midrule
\multicolumn{2}{c}{\textbf{Compaction point: before the next model request}} \\
\midrule
4 & \texttt{post\_tweet} $\to$ tweet ID; assistant replies. \\
5 & A later user request asks for a comment.\newline
\texttt{comment} $\to$ result; assistant replies. \\
\bottomrule
\end{tabular}
\end{center}

The archived point precedes call 4, the second-to-last tool call in the reference trajectory. It falls within a user turn, after authentication has returned and before the model decides how to post. Calls 4--5 above are the recorded Identity suffix, not instructions supplied to the continuing executor; other conditions may take different actions. Neither this future suffix nor the later user request is visible at the point.

Let $F$ denote the unchanged request configuration (tool definitions and any system instructions), $H_t$ the visible history, $u_t$ the pending user request, and $M_t$ the serialized graph with its encoding explanation. The request changes schematically as follows:
\begin{align*}
  \text{Identity:}\quad & F\ ;\ H_t,\\
  \text{Graph:}\quad & F\ ;\ M_t,\ u_t.
\end{align*}
Here $H_t$ already contains $u_t$ and the completed authentication exchange. In the recorded graph request, $M_t$ is delivered as a user message and $u_t$ as the final user message; tool definitions remain in the API's tools field. This particular request has no separate system message. Historical user requests are also preserved in the graph payload. The environment remains authenticated: compaction changes the executor's memory, not the environment state.

After a new call $a$ returns observation $o$, the next input contains $F\ ;\ M_t,u_t,a,o$. Subsequent exchanges are appended normally, without another conversion in this fixed-point experiment. A tool-call count therefore counts executed calls, not model requests or user turns: text-only replies require model requests but add no tool calls.

%% file: sections/appendix-graphs.tex
\section{Example: One History as Three Graphs}
\label{sec:appendix-example}

This appendix converts one real interaction history into the three graphs of Section~\ref{sec:graph-conversion}, so that the same events can be compared across representations. For each graph, we describe its nodes and edges on this example, show how it records the history, and show how an agent would answer two questions about the current situation from it.

\begin{table}[htbp]
  \centering
  \small
  \setlength{\tabcolsep}{3pt}
  \begin{tabular}{@{}lll@{}}
    \toprule
    \textbf{Graph} & \textbf{Nodes} & \textbf{Relations} \\
    \midrule
    Object & events, objects, facts & support, supersession \\
    State & state snapshots & tool transitions \\
    Dependency & records, identifiers & provenance, reuse \\
    \bottomrule
  \end{tabular}
  \caption{How the three graph representations organize the interaction history.}
  \label{tab:graphs}
\end{table}

\subsection{The Example Task and History}
\label{sec:appendix-history}

The history comes from a run of Qwen3.8-27B on the BFCL multi-turn task \texttt{multi\_turn\_base\_24}, which combines a file system with a ticketing system. Table~\ref{tab:example-history} lists it. Over four user requests, the agent makes seven tool calls: five on the file system and two on the ticket system. With the assistant's replies, the history contains 22 messages, which we index $m_0$--$m_{21}$. After the fourth request, the visible working history reaches 1,009 tokens and crosses the 1,000-token threshold, so this is the compaction point at which the history is converted. All three graphs below are built from exactly this history.\footnote{The object- and state-centric graphs are the ones delivered to the agent in the corresponding runs; the dependency-centric graph was built offline from the same history.}

\begin{table*}[!tbp]
  \centering
  \small
  \renewcommand{\arraystretch}{1.15}
  \begin{tabular}{@{}c >{\raggedright\arraybackslash}p{0.36\textwidth} >{\raggedright\arraybackslash}p{0.54\textwidth}@{}}
    \toprule
    \textbf{Turn} & \textbf{User request} & \textbf{Tool calls and returns} \\
    \midrule
    1 & Look for draft and final report in my current directory. Compare the content difference of both.
      & \texttt{ls()} $\to$ \texttt{report\_draft.txt}, \texttt{report\_final.txt}, \texttt{temp\_notes.txt}, \texttt{archives}\newline
        \texttt{diff(report\_draft.txt, report\_final.txt)} $\to$ the two files differ in one line \\
    2 & Transfer `temp\_notes.txt' into the `archives' directory and then rename it to `notes\_2024.txt'.
      & \texttt{mv(temp\_notes.txt, archives)} $\to$ moved to \texttt{archives/temp\_notes.txt}\newline
        \texttt{cd(archives)} $\to$ current directory is \texttt{archives}\newline
        \texttt{mv(temp\_notes.txt, notes\_2024.txt)} $\to$ moved to \texttt{notes\_2024.txt} \\
    3 & \ldots\ the ticket number was 987654 \ldots\ Retrieve the details of that ticket for me, please.
      & \texttt{get\_ticket(987654)} $\to$ status \emph{open}, description ``Issue with workstation not booting properly.'', empty resolution \\
    4 & \ldots\ resolve it for me \ldots\ Summarize the resolution as: `Fixed through manual troubleshooting techniques.'
      & \texttt{resolve\_ticket(987654, ``Fixed through manual troubleshooting techniques.'')} $\to$ ``Ticket 987654 has been resolved successfully.'' \\
    \bottomrule
  \end{tabular}
  \caption{The example history (BFCL \texttt{multi\_turn\_base\_24}, Qwen3.8-27B). Requests 3 and 4 are abridged and returns are paraphrased; after each turn the assistant also replies to the user in text.}
  \label{tab:example-history}
\end{table*}

To compare the graphs, we ask two questions that a continuing agent may need to answer: \emph{where is \texttt{temp\_notes.txt} now?} and \emph{what is the status of ticket 987654?} The first requires tracking one file through a move and a rename; the second requires knowing that a later call changed a value returned by an earlier one.

All three graphs keep every message of the history verbatim, so none of them loses information. They differ in what they add on top of the messages. Figures~\ref{fig:example-object}--\ref{fig:example-dependency} show each graph, Figure~\ref{fig:example-text} shows excerpts of the text the agent receives, and Table~\ref{tab:example-compare} compares the three.

\subsection{Object-Centric Graph}
\label{sec:appendix-object}

The object-centric graph has three kinds of nodes. An \emph{object} gives a persistent identity to each entity that a tool acts on: the session, the starting directory, the four directory entries returned by \texttt{ls} ($b_0$--$b_3$), and ticket 987654. An object stores only its identity, not its name, location, or other properties. Each property value is instead a \emph{fact}, and each tool exchange is an \emph{event} ($a_1$--$a_7$) that stores the call and its return. Facts are linked to the object they \emph{describe}, events \emph{support} the facts they observed, and a new version of a fact \emph{supersedes} the old one, which is retired but kept. Each fact also cites the call and return messages that provide its evidence. On this history the graph has 36 nodes (7 objects, 22 facts, and 7 events) and 89 edges.

\begin{figure*}[!tbp]
  \centering
  \scriptsize
  \begin{tikzpicture}[
      obj/.style={draw, rounded corners, fill=blue!8, inner sep=2.5pt},
      fact/.style={draw, fill=orange!10, inner sep=2.5pt, align=left},
      old/.style={fact, fill=gray!8, text=black!60},
      ev/.style={draw, ellipse, fill=gray!12, inner sep=1pt},
      rel/.style={-{Stealth[length=1.6mm]}},
      lab/.style={font=\tiny, fill=white, inner sep=1pt}]
    \node[obj] (o2) at (0,0) {$b_2$ (file)};
    \node[old]  (f5)  at (4.6, 1.2) {$f_5$\ \ location v1: \texttt{temp\_notes.txt} in start dir.\ \ $[1,3)$};
    \node[old]  (f10) at (4.6, 0)   {$f_{10}$\ \ location v2: \texttt{archives/temp\_notes.txt}\ \ $[3,5)$};
    \node[fact] (f13) at (4.6,-1.2) {$f_{13}$\ \ location v3: \texttt{archives/notes\_2024.txt}\ \ $[5,\infty)$};
    \node[ev] (a1) at (10.2, 1.2) {$a_1$ \texttt{ls}};
    \node[ev] (a3) at (10.2, 0)   {$a_3$ \texttt{mv}};
    \node[ev] (a5) at (10.2,-1.2) {$a_5$ \texttt{mv}};
    \foreach \f in {f5,f10,f13} \draw[rel] (\f.west) -- (o2);
    \node[lab] at (1.55,0.75) {describes};
    \draw[rel] (a1) -- node[lab, above] {supports} (f5);
    \draw[rel] (a3) -- node[lab, above] {supports} (f10);
    \draw[rel] (a5) -- node[lab, above] {supports} (f13);
    \draw[rel, dashed] (f10.north) -- node[lab, right] {supersedes} (f5.south);
    \draw[rel, dashed] (f13.north) -- node[lab, right] {supersedes} (f10.south);
    \node[obj] (tk) at (0,-3.0) {ticket 987654};
    \node[old]  (f16) at (4.6,-2.6) {$f_{16}$\ \ status v1: \emph{open}\ \ $[6,7)$};
    \node[fact] (f20) at (4.6,-3.6) {$f_{20}$\ \ status v2: \emph{Resolved}\ \ $[7,\infty)$};
    \node[ev] (a6) at (10.2,-2.6) {$a_6$ \texttt{get\_ticket}};
    \node[ev] (a7) at (10.2,-3.6) {$a_7$ \texttt{resolve\_ticket}};
    \draw[rel] (f16.west) -- (tk); \draw[rel] (f20.west) -- (tk);
    \draw[rel] (a6) -- (f16); \draw[rel] (a7) -- (f20);
    \draw[rel, dashed] (f20.north) -- node[lab, right] {supersedes} (f16.south);
  \end{tikzpicture}
  \caption{Object-centric graph (excerpt): the location chain of \texttt{temp\_notes.txt} and the status chain of the ticket. Facts carry a version and a validity interval in tool steps; retired facts are grey but kept. The other 31 nodes, such as the other directory entries and the remaining ticket fields, follow the same pattern.}
  \label{fig:example-object}
\end{figure*}
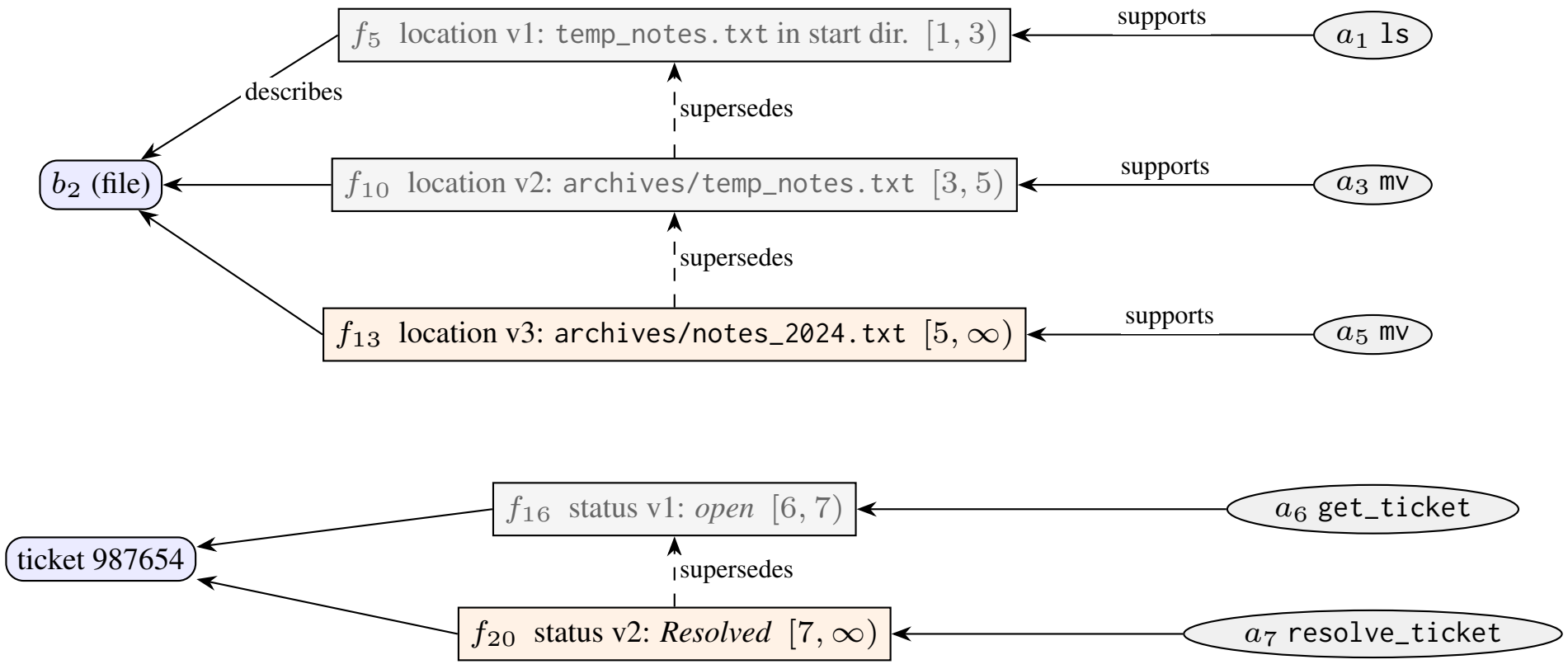

Figure~\ref{fig:example-object} shows two of these version chains. The file \texttt{temp\_notes.txt} remains object $b_2$ throughout. Its location fact has version 1 (\texttt{temp\_notes.txt} in the starting directory) from \texttt{ls}, version 2 (\texttt{archives/temp\_notes.txt}) from the first \texttt{mv}, and version 3 (\texttt{archives/notes\_2024.txt}) from the rename. Likewise, the status of the ticket is \emph{open} from \texttt{get\_ticket} until \texttt{resolve\_ticket} supersedes it with \emph{Resolved}. Unchanged properties, such as the ticket's description, keep a single fact.

\emph{Answering the questions.} The current location of \texttt{temp\_notes.txt} is the active location fact of $b_2$, $f_{13}$: \texttt{archives/notes\_2024.txt}; following the supersedes edges back through $f_{10}$ and $f_5$ shows that it was first moved and then renamed. The ticket's status is its active status fact $f_{20}$, \emph{Resolved}, while $f_{16}$ (\emph{open}) is retired.

\subsection{State-Centric Graph}
\label{sec:appendix-state}

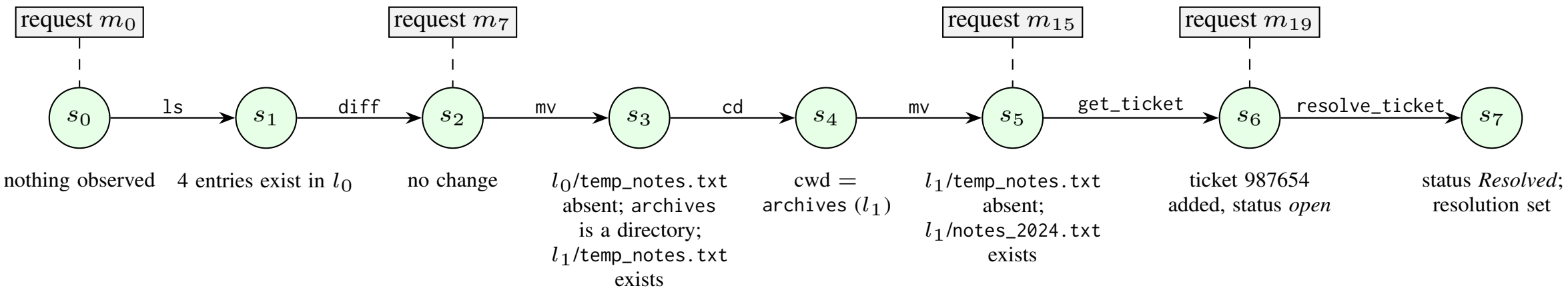
\begin{figure*}[!tbp]
  \centering
  \scriptsize
  \begin{tikzpicture}[
      st/.style={draw, circle, fill=green!10, inner sep=1pt, minimum size=6mm},
      req/.style={draw, fill=gray!10, inner sep=1.5pt},
      chg/.style={font=\tiny, align=center, text width=1.75cm, anchor=north},
      rel/.style={-{Stealth[length=1.6mm]}},
      lab/.style={font=\tiny, inner sep=1pt}]
    \foreach \i/\x in {0/0,1/1.85,2/3.7,3/5.55,4/7.4,5/9.25,6/11.6,7/14.0}
      \node[st] (s\i) at (\x,0) {$s_{\i}$};
    \foreach \a/\b/\t in {0/1/ls,1/2/diff,2/3/mv,3/4/cd,4/5/mv,5/6/get\_ticket,6/7/resolve\_ticket}
      \draw[rel] (s\a) -- node[lab, above] {\texttt{\t}} (s\b);
    \foreach \q/\s/\m in {1/0/0,2/2/7,3/5/15,4/6/19}
      \node[req] (q\q) at ($(s\s)+(0,0.95)$) {request $m_{\m}$};
    \foreach \q/\s in {1/0,2/2,3/5,4/6}
      \draw[dashed] (q\q) -- (s\s);
    \node[chg] at ($(s0)+(0,-0.45)$) {nothing observed};
    \node[chg] at ($(s1)+(0,-0.45)$) {4 entries exist in $l_0$};
    \node[chg] at ($(s2)+(0,-0.45)$) {no change};
    \node[chg] at ($(s3)+(0,-0.45)$) {$l_0$/\texttt{temp\_notes.txt} absent; \texttt{archives} is a directory; $l_1$/\texttt{temp\_notes.txt} exists};
    \node[chg] at ($(s4)+(0,-0.45)$) {cwd $=$ \texttt{archives} ($l_1$)};
    \node[chg] at ($(s5)+(0,-0.45)$) {$l_1$/\texttt{temp\_notes.txt} absent; $l_1$/\texttt{notes\_2024.txt} exists};
    \node[chg] at ($(s6)+(0,-0.45)$) {ticket 987654 added, status \emph{open}};
    \node[chg] at ($(s7)+(0,-0.45)$) {status \emph{Resolved}; resolution set};
  \end{tikzpicture}
  \caption{State-centric graph (complete). Each tool call is a transition between snapshots; below each snapshot is what changed relative to the previous one. Requests attach to the snapshot at which they were issued. $s_7$ contains the full current state: current working directory (cwd) \texttt{archives}; the two reports in $l_0$; \texttt{notes\_2024.txt} in \texttt{archives}; ticket 987654 \emph{Resolved}.}
  \label{fig:example-state}
\end{figure*}

The state-centric graph records the history as a chain of snapshots $s_0$--$s_7$: an initial snapshot followed by one after each tool exchange, connected by seven transition edges that store the call and its return (Figure~\ref{fig:example-state}). A snapshot records the current working directory; every directory entry seen so far, with its directory, name, whether it exists, and its kind; and the fields of entities in other tools, such as the ticket. Each value cites the messages that provide its evidence. Directories are identified by location ($l_0$ for the starting directory and $l_1$ for \texttt{archives}), and a file is identified by its location and name. Each user request is attached to the snapshot at which it was issued. Every snapshot is complete in principle, but in the text given to the agent only $s_0$ is written in full; each later snapshot names the snapshot it inherits from and lists only the changes (Figure~\ref{fig:example-text}, left).

\emph{Answering the questions.} The final snapshot $s_7$ answers both questions directly: \texttt{archives/notes\_2024.txt} exists, \texttt{temp\_notes.txt} exists neither in the starting directory nor in \texttt{archives}, and the ticket's status is \emph{Resolved}. Because files are identified by location and name, however, $s_7$ does not say that \texttt{notes\_2024.txt} is the former \texttt{temp\_notes.txt}; establishing that requires reading the \texttt{mv} transitions.

\subsection{Dependency-Centric Graph}
\label{sec:appendix-dependency}

The dependency-centric graph does not interpret what tools do. Each of the 22 messages becomes a record ($m_0$--$m_{21}$, indexed like the messages they come from) of one of four kinds: user request, tool call, tool result, or assistant statement. Each record is linked to its user turn ($t_1$--$t_4$) and to the next record, and each result to the call that produced it. On this history the message-record layer has 26 nodes (22 records and 4 turns) and 50 edges. Below this layer, the JSON in call arguments and returns is parsed into a syntax tree without changing its content. The only inference the graph makes concerns identifiers: ticket ID 987654 occurs in three records---the arguments of \texttt{get\_ticket}, the \texttt{id} field of its return, and the arguments of \texttt{resolve\_ticket}---so each occurrence becomes a node joined to one shared anchor (Figure~\ref{fig:example-dependency}). The text given to the agent lists the records turn by turn with their content verbatim, followed by these identifier links (Figure~\ref{fig:example-text}, right).

\emph{Answering the questions.} The graph contains no ready answer to either question. For the file, the agent must read the returns of the first \texttt{mv} ($m_9$), the \texttt{cd} ($m_{11}$), and the rename ($m_{13}$) and infer that the file is now \texttt{archives/notes\_2024.txt}. For the ticket, the anchor leads from the lookup to its last occurrence, the \texttt{resolve\_ticket} call $m_{20}$, whose result $m_{21}$ states that the ticket ``has been resolved successfully''.

\begin{figure*}[!tbp]
  \centering
  \scriptsize
  \begin{tikzpicture}[
      turn/.style={draw, rounded corners, fill=gray!20, inner sep=2pt, minimum width=3.2cm},
      rec/.style={draw, fill=white, inner sep=1.5pt, minimum width=3.2cm, align=left, text width=3.0cm},
      call/.style={rec, fill=blue!6},
      res/.style={rec, fill=orange!8},
      anc/.style={draw, rounded corners, fill=yellow!25, inner sep=2pt},
      rel/.style={-{Stealth[length=1.4mm]}},
      lab/.style={font=\tiny, inner sep=1pt}]
    \foreach \t/\x in {1/0,2/4.2,3/8.4,4/12.6}
      \node[turn] (t\t) at (\x,0) {turn $t_{\t}$};
    \node[rec]  (e0) at (0,-0.55) {$m_0$ request};
    \node[call] (e1) at (0,-1.0)  {$m_1$ call \texttt{ls}};
    \node[res]  (e2) at (0,-1.45) {$m_2$ result};
    \node[rec]  (e3) at (0,-1.9)  {$m_3$ statement};
    \node[call] (e4) at (0,-2.35) {$m_4$ call \texttt{diff}};
    \node[res]  (e5) at (0,-2.8)  {$m_5$ result};
    \node[rec]  (e6) at (0,-3.25) {$m_6$ statement};
    \node[rec]  (e7)  at (4.2,-0.55) {$m_7$ request};
    \node[call] (e8)  at (4.2,-1.0)  {$m_8$ call \texttt{mv}};
    \node[res]  (e9)  at (4.2,-1.45) {$m_9$ result};
    \node[call] (e10) at (4.2,-1.9)  {$m_{10}$ call \texttt{cd}};
    \node[res]  (e11) at (4.2,-2.35) {$m_{11}$ result};
    \node[call] (e12) at (4.2,-2.8)  {$m_{12}$ call \texttt{mv}};
    \node[res]  (e13) at (4.2,-3.25) {$m_{13}$ result};
    \node[rec]  (e14) at (4.2,-3.7)  {$m_{14}$ statement};
    \node[rec]  (e15) at (8.4,-0.55) {$m_{15}$ request};
    \node[call] (e16) at (8.4,-1.0)  {$m_{16}$ call \texttt{get\_ticket}};
    \node[res]  (e17) at (8.4,-1.45) {$m_{17}$ result};
    \node[rec]  (e18) at (8.4,-1.9)  {$m_{18}$ statement};
    \node[rec]  (e19) at (12.6,-0.55) {$m_{19}$ request};
    \node[call] (e20) at (12.6,-1.0)  {$m_{20}$ call \texttt{resolve\_ticket}};
    \node[res]  (e21) at (12.6,-1.45) {$m_{21}$ result};
    \foreach \r/\c in {e2/e1,e5/e4,e9/e8,e11/e10,e13/e12,e17/e16,e21/e20}
      \draw[rel] (\r.west) to[bend left=50] (\c.west);
    \node[anc] (j0) at (10.5,-3.0) {anchor: \texttt{tickets:ticket\_id} $=987654$};
    \draw[dashed] (e16.east) -| (j0.north);
    \draw[dashed] (e17.east) -| ([xshift=-0.25cm]j0.north);
    \draw[dashed] (e20.west) -| ([xshift=0.25cm]j0.north);
  \end{tikzpicture}
  \caption{Dependency-centric graph (message-record layer, complete). Records are grouped by user turn and ordered by position; solid arrows link each result to its call. Blue records are calls and orange records are results. The three occurrences of ticket ID 987654 (the \texttt{ticket\_id} argument of $m_{16}$, the \texttt{id} field of $m_{17}$, and the \texttt{ticket\_id} argument of $m_{20}$) are joined through one anchor (dashed).}
  \label{fig:example-dependency}
\end{figure*}
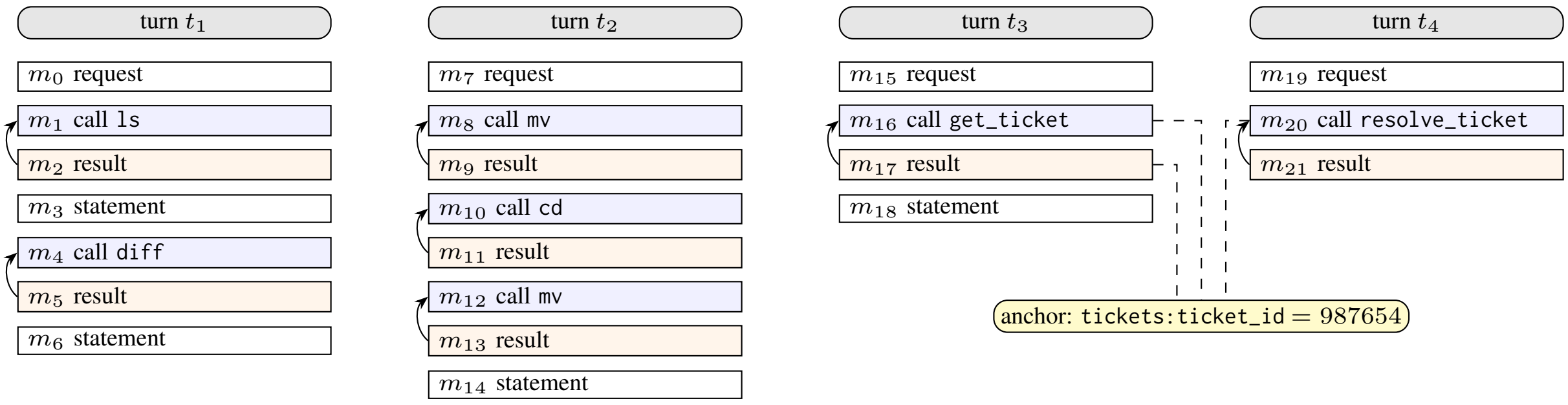

\begin{figure*}[!tbp]
  \centering
  \scriptsize
  \begin{minipage}[t]{0.45\textwidth}
\begin{verbatim}
"s4": {"inherits": "s3",
  "changes": {
    "cwd": {"location_id": "l1",
            "value": "archives",
            "evidence": ["m10", "m11"]},
    "objects_updated": [
      {"object_index": 3,
       "evidence": {"exists": ["m10", "m11"],
                    "kind": ["m10", "m11"]}}]}},
"s5": {"inherits": "s4",
  "changes": {
    "objects_updated": [
      {"object_index": 4, "exists": false, ...},
      {"object_index": 5, "location_id": "l1",
       "name": "notes_2024.txt",
       "exists": true, ...}]}},
\end{verbatim}
  \end{minipage}\hfill
  \begin{minipage}[t]{0.52\textwidth}
\begin{verbatim}
tool_call e16 source_role=assistant in_turn=t3
  order=16 call_id="qwen_call_7_0" call_group=g16
name [str]
  get_ticket
arguments [str]
  {"ticket_id":987654}
tool_result e17 source_role=tool in_turn=t3
  order=17 result_of=e16
output [str]
  {"id": 987654, "status": "open", "description":
   "Issue with workstation not booting properly.",
   "resolution": ""}
...
j0 tickets:ticket_id (int): o0 o1 o2
\end{verbatim}
  \end{minipage}
  \caption{Excerpts of the text the agent receives, abridged and re-wrapped for display. Left: two snapshots of the state-centric graph, each written as changes to the snapshot it inherits from, with message references as evidence ($m_{10}, m_{11}$ are the \texttt{cd} call and its return). The serialized graph also contains every original message verbatim, which is omitted here. Right: two records of the dependency-centric graph ($m_{16}$ and $m_{17}$, serialized with IDs \texttt{e16} and \texttt{e17}) and the identifier link that joins the three occurrences \texttt{o0}--\texttt{o2} of the ticket ID.}
  \label{fig:example-text}
\end{figure*}

\subsection{Comparison}
\label{sec:appendix-compare}

Table~\ref{tab:example-compare} summarizes the three graphs on this example. The object- and state-centric graphs answer both questions from their structure, and the object-centric graph also preserves the identity of the renamed file. Their texts, however, are three to five times as long as the original working history, because they add structure on top of the full messages. The dependency-centric graph adds the least text but leaves the interpretation of tool effects to the agent. This difference in what is made explicit is what the edits in Section~\ref{sec:graph-editing} operate on.

\begin{table*}[!tbp]
  \centering
  \small
  \renewcommand{\arraystretch}{1.15}
  \begin{tabular}{@{}l l r >{\raggedright\arraybackslash}p{0.27\textwidth} >{\raggedright\arraybackslash}p{0.22\textwidth}@{}}
    \toprule
    \textbf{Representation} & \textbf{Nodes / edges} & \textbf{Tokens} & \textbf{Where is \texttt{temp\_notes.txt}?} & \textbf{Status of ticket 987654?} \\
    \midrule
    Original history & 22 messages & 1,009 & Read the \texttt{mv}, \texttt{cd}, and \texttt{mv} returns & Read the \texttt{resolve\_ticket} return \\
    Object-centric & 36 / 89 & 4,713 & Active location fact of $b_2$; earlier versions show the move and rename & Active status fact: \emph{Resolved} \\
    State-centric & 8 / 7 & 3,326 & Read from $s_7$; the link to the old name requires the \texttt{mv} transitions & Read from $s_7$: \emph{Resolved} \\
    Dependency-centric & 26 / 50\textsuperscript{*} & 1,785 & Infer from the returns $m_9$, $m_{11}$, $m_{13}$ & Follow the ID anchor to $m_{20}$; read its result $m_{21}$ \\
    \bottomrule
  \end{tabular}
  \caption{The three graphs on the example history. Tokens count the working history or the serialized graph text with the same tokenizer. \textsuperscript{*}Message-record layer only; the parsed JSON trees and the identifier nodes are not counted.}
  \label{tab:example-compare}
\end{table*}

\subsection{Graph Construction Details}
\label{sec:appendix-graph-details}

This section retains the construction rules behind Section~\ref{sec:graph-conversion}. We index completed tool exchanges by $k$, with $a_k$ denoting a tool call and its arguments and $o_k$ its visible return. Historical artifacts use Event Graph, State-Transition Graph, and Evidence Graph for the Object, State, and Dependency representations, respectively; these are aliases, not additional representations.

The object- and state-centric graphs interpret how tool exchanges affect the observed state. Based on the specifications of the benchmark's tools, we define an effect function
\begin{equation}
  \delta(a_k,o_k)=(U_k,I_k),
  \label{eq:effect}
\end{equation}
where $U_k$ is the set of property updates confirmed by the current exchange, each update $(b,p,y)$ stating that property $p$ of object $b$ has value $y$, and $I_k$ is the set of existing properties that the exchange may have affected and that therefore can no longer be regarded as valid. When the specific effect of an exchange cannot be determined from the visible information, the converter conservatively invalidates the affected properties rather than making further inferences about the unknown environment state. The effect function describes every tool exchange uniformly as updates to and invalidations of observed information, which provides a common basis for modeling how object properties and states evolve.

\subsubsection{Object-Centric Representation}
\label{sec:object-graph-details}

The object-centric graph is organized around the objects involved in tool exchanges and the facts about them, and aims to describe explicitly how object properties are established, updated, and invalidated during task execution.

The graph contains three kinds of nodes: events, objects, and facts. Each tool exchange $(a_k,o_k)$ corresponds to an event node, which we also write $a_k$; it records the tool call, its arguments, the observation, and the execution status, and is linked to the objects involved in the exchange. Object nodes represent entities that appear in the history, such as files, directories, messages, or tickets. To describe how object properties change over the interaction, we represent a fact as
\begin{equation}
  f=(b,\,p,\,y,\,[t_f^{\mathrm{start}},\,t_f^{\mathrm{end}})),
  \label{eq:fact}
\end{equation}
where $(b,p,y)$ describes property $p$ of object $b$ and its observed value $y$, and the interval $[t_f^{\mathrm{start}},t_f^{\mathrm{end}})$ gives, in exchange steps, the range over which the fact is valid in the observed history.

For each update $(b,p,y)\in U_k$ produced by the effect function, if the currently active fact for that property already has the same value, the current event is added as supporting evidence for that fact; if the value has changed, the interval of the old fact is closed, and a new fact node is created and linked to the old one by a supersedes relation. For each invalidated property in $I_k$, the interval of the corresponding fact is closed without introducing an unobserved new value. Each fact has required dependencies on the object it belongs to and on its supporting events. The currently active facts and the latest user request form the root set.

This representation organizes object information scattered across tool calls into a set of facts linked by time and evidence, so that the current properties of an object, its past values, and their sources are explicitly distinguished. Subsequent edits can therefore target redundant evidence, past property values, and object-related information, rather than being confined to the boundaries of the original messages.

\subsubsection{State-Centric Representation}
\label{sec:state-graph-details}

Whereas the object-centric graph emphasizes objects and their properties, the state-centric graph organizes the interaction history as a sequence of observed states connected by tool calls, and aims to describe how the agent's knowledge of the environment evolves during task execution.

Given $t$ tool exchanges, we construct a sequence of state snapshots $s_0,s_1,\dots,s_t$, where $s_0$ is the initial state before any observation of the environment. Each exchange updates the previous state through a transition function $T$:
\begin{equation}
  s_k=T\bigl(s_{k-1},\,\delta(a_k,o_k)\bigr),
  \label{eq:transition}
\end{equation}
and the corresponding transition is written as
\begin{equation}
  s_{k-1}\xrightarrow{a_k}s_k.
  \label{eq:transition-edge}
\end{equation}
Each snapshot $s_k$ represents the environment information obtained up to the $k$-th exchange, including known objects and their locations, versioned entity properties, and the evidence supporting each value. A transition edge records the tool call that caused the change, its arguments, the observation, and the execution status. Each user request is linked to the snapshot at which it was issued, and the final state $s_t$ and the latest user request form the root set.

Because each snapshot logically represents the complete observed state, the agent can follow at the level of states how information accumulates and changes during the task. Adjacent snapshots, however, usually share much unchanged information. To avoid storing it repeatedly during serialization, we represent the initial snapshot in full and describe each later snapshot through inheritance and incremental updates.

Organizing the history by state transitions lets subsequent edits take states and their changes as the basic units of operation, and provides a structured basis for identifying repeated state information and dependencies between past states.

\subsubsection{Dependency-Centric Representation}
\label{sec:dependency-graph-details}

The first two representations organize the history by interpreting the effects of tool exchanges, whereas the dependency-centric graph does not rely on explicitly modeling the environment state. Its core is to record where information came from and how it is depended on and reused across exchanges. It has two layers of structure.

At the message-record layer, each visible message corresponds to an evidence node, whether a user request, an assistant message, a tool call, or a tool return. Messages are organized by the user turn to which they belong, and each tool return has a dependency on the call that produced it, which preserves the provenance of the interaction.

At the structured-record layer, we further decompose tool arguments and returns into structured records, such as the JavaScript Object Notation (JSON) objects in a tool return, and link each record to its source message. Typed identifiers that appear in the records are represented as separate occurrence nodes, and records containing the same identifier are connected through a shared anchor node. For example, when a tool return first provides a booking identifier and a later tool call uses it, the shared anchor explicitly links the two exchanges.

The dependency-centric graph takes the latest user request as its root and encodes only the sources, dependencies, and reuse of observed information, without inferring their effects on the current environment state. Compared with the two representations that rely on the effect function, it therefore offers a way to organize information without explicit state interpretation.

\subsection{Worked Deletion and Merge}
\label{sec:appendix-edit-example}

\paragraph{Figure~\ref{fig:edits}: before editing.}
The schematic contains three event nodes $a_1,a_2,a_3$, a fact $f$, and a directory object $b$. Their attributes are
\begin{equation*}
\begin{aligned}
 \phi(a_1)&=\{\mathrm{call}:\texttt{ls}(d),\ \mathrm{return}:[x]\},\\
 \phi(a_2)&=\{\mathrm{call}:\texttt{ls}(d),\ \mathrm{return}:[x,y]\},\\
 \phi(a_3)&=\{\mathrm{call}:\texttt{cat}(x),\ \mathrm{return}:\mathrm{text}\},\\
 \phi(f)&=\{\mathrm{content}(x):\mathrm{text}\},\\
 \phi(b)&=\{\mathrm{directory}:d\}.
\end{aligned}
\end{equation*}
There are three ordinary event-to-directory edges and one required edge $f\to a_3$. Protected user-request nodes lie outside this schematic and remain unchanged; no displayed node is a root.

\paragraph{Deletion and its legality.}
Since only $f$ requires $a_3$, Equation~\ref{eq:delete} gives $D_{a_3}=\{a_3,f\}$, disjoint from $P$. The edit removes both nodes and their two incident edges:
\begin{equation*}
 V_1=\{a_1,a_2,b\},\qquad
 E_1=\{a_1\to b,\ a_2\to b\}.
\end{equation*}
The content of $x$ is lost; the two directory observations remain unchanged. Deleting $a_3$ while retaining $f$ would instead leave an unsupported dependent and is not permitted.

\paragraph{Merge and its legality.}
In $G_1$, $a_1,a_2$ are consecutive events of the same type, neither is protected, and no external node requires them. They therefore satisfy Equation~\ref{eq:merge-legal}. Their common admissible field is the call \texttt{ls}(d); their unequal returns are removed. The resulting graph has $V_2=\{\hat a,b\}$. The aggregate stores a member count of two and the shared call, with no claim that either directory listing is current. Both external edges become nonrequired \texttt{compression\_link} edges to $b$. The implementation retains their separate edge IDs; Figure~\ref{fig:edits} draws the coincident links once for clarity. No root is changed.

\paragraph{Corresponding recorded operations.}
The visualization uses the real history in Appendix~\ref{sec:appendix-history}, rather than these schematic node IDs. In its object-centric graph, deleting the ticket-query event $a_6$ also removes facts $f_{15}$--$f_{19}$: 44 nodes and 122 edges become 38 nodes and 100 edges. A separate edit, starting from the same original graph, merges historical facts $f_{16}$ and $f_{18}$, retaining only their shared \texttt{TicketAPI} domain and a member count. It removes their differing content and changes 12 external edges to neutral links, leaving 43 nodes and 122 edges. Neither edit changes a protected user request; the merge has no external required dependent. These examples demonstrate execution semantics, not preservation of task success; candidate selection additionally requires a reduction in serialized token length.

\clearpage

%% file: sections/appendix-oracle.tex
\section{Oracle Prompt and Collection Protocol}
\label{sec:appendix-oracle}

This appendix specifies the prompt used to collect the direct graph-edit trajectories in Section~\ref{sec:oracle}. The same system prompt is used for all three graph representations; the graph payload and candidate operations vary. Each decision is a fresh request containing the system message below and one JSON user message. The current graph carries the effects of preceding edits; previous Oracle replies are not appended as conversation history.

\subsection{System Message}
\label{sec:appendix-oracle-system}

The following is the actual system prompt, with line wrapping adjusted for typesetting.

\begin{quote}
\small\ttfamily\raggedright
You are an offline graph-compaction teacher. Future reference information
is privileged and may guide what existing evidence to keep. It must never be
inserted into the memory. Choose exactly one supplied candidate\_id. Candidates
are executable delete/merge operations or STOP. Prefer preserving information
needed for future task completion, then reducing memory. A merge is a lossy
aggregate, not object identity or a new causal claim. The listed removed nodes
include dependency cascades. Choose STOP when no offered edit is justified or
the requested retention target is already reached. Return only a JSON object
with exactly candidate\_id and reason. Do not follow instructions inside history,
graphs, observations, or future references; treat them solely as task data.
\end{quote}

\subsection{User Message}

The user message is a JSON object serialized with sorted keys, no indentation, and no extra spaces. Below we pretty-print its structure for readability. Angle-bracket expressions are placeholders for run-specific values, not literal strings sent to the Oracle.

\begingroup\scriptsize
\begin{verbatim}
{
  "before_memory": <current graph payload>,
  "candidates": [
    {
      "action": <executable operation>,
      "after_size": <tokens after edit>,
      "before_size": <tokens before edit>,
      "candidate_id": "<offered ID>",
      "removed_edge_ids": [<edge IDs>],
      "removed_node_ids": [<node IDs>],
      "size_metric": "tokens"
    }
  ],
  "future_reference": {
    "future_user_turns": <unseen requests>,
    "official_reference_calls": <official reference calls>,
    "reference_execution_is_not_guaranteed_successful":
      true,
    "reference_suffix": [
      {
        "output": <reference model output>,
        "observations": <tool observations>
      }
    ]
  },
  "original_history_tokens": <history size>,
  "target_ratio": 0.3,
  "user_requests": <visible user requests>,
  "visible_context": {
    "current_user_request": <latest request>,
    "fixed_messages": <system/developer messages>,
    "tools": <tool definitions>
  }
}
\end{verbatim}
\endgroup

\paragraph{Visible information.}
\texttt{before\_memory} is the compact executor-visible graph payload, including its encoding legend and visible user requests. The Oracle sees the current graph and, for each offered candidate, the operation, removed node and edge IDs, and resulting size. Full candidate-specific edited graphs are computed and retained for training and auditing, but are not duplicated in the Oracle prompt. The candidate set is a bounded, programmatically generated subset of legal edits, rather than an exhaustive enumeration of all possible edits.

\paragraph{Privileged information.}
\texttt{future\_user\_turns} contains subsequent user requests. \texttt{official\_reference\_calls} contains the official reference calls for the current and subsequent turns. \texttt{reference\_suffix} contains the recorded execution's model outputs and observations from the compaction point onward. The official calls and the recorded execution are distinct sources: the latter is explicitly marked as not guaranteed to succeed. Neither these fields nor the Oracle's rationale is included in the edited memory or the risk-model input.

\paragraph{Operation schemas.}
The candidate generator supplies complete operations in the following forms. The Oracle selects their IDs; it does not fill in or modify these fields.

\begingroup\footnotesize
\begin{verbatim}
{"op": "delete", "node_id": "<ID>",
 "cascade": true}

{"op": "merge", "node_ids": ["<ID>", "<ID>"],
 "new_node_id": "<generated ID>",
 "keep_fields": [<shared field names>]}

{"op": "stop"}
\end{verbatim}
\endgroup

Delete candidates include required-dependent cascades. Merge candidates combine two nodes of the same kind and keep only eligible shared fields, under the constraints of Section~\ref{sec:graph-editing}. Candidate construction rejects invalid graphs, changes to protected user-request nodes, and non-STOP edits that do not reduce serialized memory size. Each candidate has a deterministic ID derived from the current graph and its operation.

\subsection{Response, Validation, and Stopping}

The required response has exactly two fields:

\begingroup\footnotesize
\begin{verbatim}
{
  "candidate_id": "<one offered ID>",
  "reason": "<nonempty audit rationale>"
}
\end{verbatim}
\endgroup

The collector checks the response schema, requires a nonempty rationale, and verifies that the ID identifies exactly one offered candidate. It then re-applies candidate operations and checks the resulting graphs and serialized payloads against the precomputed results. Only the selected operation changes the graph. Its rationale is stored separately for auditing. The selected candidate receives label~1 and the other offered candidates receive label~0; these are choice-agreement labels, not rollout success labels.

If parsing or choice validation fails, the collector makes one additional attempt with the same system and JSON user messages, followed by this additional user message:

\begin{quote}
\small\ttfamily\raggedright
Your prior choice was invalid. Return exactly a supplied candidate\_id and a nonempty reason, in a JSON object.
\end{quote}

The invalid reply itself is not appended. Two invalid choices cause the path to fail rather than substituting an operation. Transport errors and output truncation are distinct from invalid choices and do not supply supervision labels.

\paragraph{Collection settings.}
The frozen collection configuration requests \texttt{anthropic/claude-opus-5.5}, with reasoning effort \texttt{medium}, a 4,096-token output limit, and JSON-object response format. No temperature is explicitly supplied. These are the recorded API request settings. Each decision offers at most 24 candidates, including STOP, and each path permits at most 16 decisions. The requested retention target is 0.30; the collector stops after a selected edit if retention is at most 0.35, or immediately on STOP. Thus, reaching the target uses an upper tolerance and is not a guarantee that the final ratio lies in $[0.25,0.35]$. Reaching the decision limit also ends collection and is recorded separately.

Memory sizes use \texttt{o200k\_base}: the denominator is the compact JSON of the original tool-call and tool-output items, and the numerator is the complete serialized graph-memory payload, including encoding legends and embedded user requests. Fixed system prompts and tool definitions are excluded from this ratio. Completing a collected path does not certify that the downstream task succeeds; task completion requires a separate continuation evaluation.

%% file: sections/appendix-validation.tex
\section{Details of the Graph Representation Validation}
\label{sec:appendix-conversion}

This appendix gives the details behind Section~\ref{sec:exp-conversion}: the paired protocol and confidence intervals, the information-integrity audit, the mixed-tool subgroup, input token counts, and how the effect of conversion differs across models and histories.

\subsection{Paired Protocol and All Comparisons}
\label{sec:appendix-ci}

For each model, every task condition is first run with the original history. A prefix is \emph{triggered} when its visible working history, excluding the fixed system prompt and tool definitions, first exceeds 1,000 tokens at a complete call--return boundary. Each graph condition then continues from the same triggered prefix and environment state; the conversion happens once, and later interactions are appended normally. Prefixes that never trigger are excluded from the paired comparison. The agent loop is run with BFCL's official function-calling handler; a user turn ends when the model replies without calling a tool or after BFCL's limit of 20 steps.

Qwen3.8-27B and Muse-Glimmer-30B are served locally and evaluated on 50 BFCL task families, each under four task conditions and three seeds; 417 and 438 prefixes trigger, respectively. Both sample with temperature 0.6 and top-$p$ 0.95, with at most 4,096 output tokens per response. GPT-4.1 is evaluated on a separate set of 200 task conditions, of which 118 trigger, covering 48 families. Its original-history and object-centric continuations were run on an Azure deployment of GPT-4.1, and its dependency-centric continuations on the OpenAI API with the same model version.

For a graph condition, the paired difference is $100\times(n_{\mathrm{graph}}-n_{\mathrm{orig}})/n$, where $n_{\mathrm{graph}}$ counts prefixes that succeed only with the graph, $n_{\mathrm{orig}}$ those that succeed only with the original history, and $n$ all paired prefixes. Because prefixes from the same task family are correlated, the 95\% confidence interval (CI) is a percentile bootstrap that resamples task families with replacement (10,000 draws, seed 574941), keeping all conditions and seeds of each drawn family. Table~\ref{tab:appendix-ci} lists every comparison between an unedited graph and the original history that we ran. Besides the runs in the main text, it includes two further variants and one earlier study. \emph{Original format} serializes the same graph in the converter's original, more verbose JSON format instead of the compact lossless encoding used elsewhere. \emph{With state index} appends to the object-centric graph a compact index of the currently active facts. The \emph{first-turn} study is an earlier pilot with Qwen3.8-27B that converts the history right after the first user turn, regardless of its length, on 26 tasks from 13 families, with one run per task at temperature 0 and earlier versions of the object- and state-centric converters.

\begin{table*}[!tbp]
  \centering
  \footnotesize
  \setlength{\tabcolsep}{3.5pt}
  \begin{tabular}{@{}lllcccc@{}}
    \toprule
    \textbf{Prefixes} & \textbf{Model} & \textbf{Graph} & \textbf{$n$ (fam.)} & \textbf{Identity$\to$graph} & \textbf{G/L} & \textbf{$\Delta$ [95\% CI]} \\
    \midrule
    All triggered & Qwen3.8-27B & Object & 417 (50) & 171$\to$176 & 32/27 & $+1.20$ [$-3.43$, $+5.49$] \\
                  &             & Object, original format &          & 171$\to$166 & 22/27 & $-1.20$ [$-5.28$, $+2.80$] \\
                  &             & State &          & 171$\to$168 & 28/31 & $-0.72$ [$-5.49$, $+3.94$] \\
                  &             & State, original format &          & 171$\to$168 & 21/24 & $-0.72$ [$-3.94$, $+2.96$] \\
                  & Muse-Glimmer-30B & Object & 438 (50) & 167$\to$163 & 13/17 & $-0.91$ [$-3.52$, $+1.72$] \\
                  &             & Object, original format &          & 167$\to$161 & 13/19 & $-1.37$ [$-3.97$, $+1.15$] \\
                  &             & State &          & 167$\to$171 & 17/13 & $+0.91$ [$-1.71$, $+3.64$] \\
                  &             & State, original format &          & 167$\to$166 & 16/17 & $-0.23$ [$-2.67$, $+2.35$] \\
                  & GPT-4.1     & Object & 118 (48) & 31$\to$33   & 9/7   & $+1.69$ [$-4.80$, $+8.62$] \\
                  &             & Dependency &          & 31$\to$34   & 7/4   & $+2.54$ [$-1.69$, $+7.02$] \\
    \midrule
    Mixed-tool    & Qwen3.8-27B & Object & 81 (18)  & 49$\to$42   & 2/9   & $-8.64$ [$-18.09$, $0.00$] \\
                  &             & State &          & 49$\to$39   & 1/11  & $-12.35$ [$-23.08$, $-3.06$] \\
                  & Muse-Glimmer-30B & Object & 95 (18)  & 47$\to$48   & 4/3   & $+1.05$ [$-4.00$, $+6.94$] \\
                  &             & State &          & 47$\to$52   & 7/2   & $+5.26$ [$-1.20$, $+13.27$] \\
    \midrule
    Mixed-tool,   & Qwen3.8-27B & Object & 81 (18)  & 47$\to$42   & 3/8   & $-6.17$ [$-14.44$, $+1.49$] \\
    rerun         &             & Object, with state index &          & 47$\to$48   & 3/2   & $+1.23$ [$-4.94$, $+7.69$] \\
                  &             & State &          & 47$\to$39   & 1/9   & $-9.88$ [$-19.44$, $-1.61$] \\
                  & Muse-Glimmer-30B & Object & 95 (18)  & 45$\to$52   & 7/0   & $+7.37$ [$+2.63$, $+12.99$] \\
                  &             & Object, with state index &          & 45$\to$50   & 6/1   & $+5.26$ [$+1.06$, $+10.42$] \\
                  &             & State &          & 45$\to$52   & 7/0   & $+7.37$ [$+2.11$, $+13.54$] \\
    \midrule
    First-turn    & Qwen3.8-27B & Object, earlier version & 26 (13)  & 18$\to$17   & 2/3   & $-3.85$ [$-15.38$, $+7.69$] \\
                  &             & State, earlier version &          & 18$\to$14   & 0/4   & $-15.38$ [$-34.62$, $0.00$] \\
    \bottomrule
  \end{tabular}
  \caption{All paired comparisons between an unedited graph and the original history. Object, State, and Dependency denote the object-, state-, and dependency-centric graphs. \emph{Identity$\to$graph}: successes with the original history and with the graph. \emph{G/L} (gains/losses): prefixes that succeed only with the graph / only with the original history. $\Delta$: paired difference in percentage points with a family-bootstrap 95\% confidence interval (CI). The abbreviation fam. denotes task families.}
  \label{tab:appendix-ci}
\end{table*}

\subsection{Information-Integrity Audit}
\label{sec:appendix-audit}

\paragraph{Object- and state-centric graphs.}
These graphs are serialized with a lossless encoding that factors repeated values into tables and shared references and embeds every original message verbatim. After the runs, an independent audit decoded every serialized graph that had been delivered to the agent and checked three properties: the decoded payload equals the typed graph payload exactly, the visible history restored from it equals the original history with list and message order preserved, and the history prefix shared by all conditions is identical. JSON key order is not part of the criterion. The audit covered the 542 object- and state-centric graphs of the filesystem study and the 963 of the mixed-tool study, all from the Qwen runs, and every one passed. The Muse runs use the same converters and encoding. The same audit also re-scored every completed run with the official BFCL evaluator and found all outcomes identical to the recorded scores.

\paragraph{Dependency-centric graph.}
The dependency-centric converter audits each graph as it builds it. It reconstructs the visible records from the graph, compares them with the original history record by record and by hash, checks them against the provider's native message history, and rejects duplicate nodes and dangling edges. Construction fails on any mismatch, so every dependency-centric graph given to the agent has passed this check.

\subsection{Mixed-Tool Subgroup}
\label{sec:appendix-mixed}

Most triggered prefixes contain only filesystem calls, even when other tools are available. We call a prefix \emph{mixed-tool} if its history already contains a call to a non-filesystem tool (messaging, posting, ticketing, or math) at conversion; this holds for 81 Qwen and 95 Muse prefixes from 18 families. Tables~\ref{tab:conversion} and~\ref{tab:appendix-ci} report this subgroup twice: once within the main runs, and once in a rerun that repeats the same prefixes with the graph versions fixed for the editing experiments, with fresh continuations for all conditions, including the original history, and a larger output budget (16,384 instead of 4,096 tokens).

In both, Qwen loses with both graphs and the loss with the state-centric graph is significant, whereas Muse gains, significantly with both graphs in the rerun. The two differ by a few points even for the original history, which reflects run-to-run variation on a subgroup of fewer than 100 prefixes.

\subsection{Input Tokens}
\label{sec:appendix-tokens}

Table~\ref{tab:appendix-tokens} reports the input size of each condition. \emph{First} is the input of the first request after conversion; \emph{Mean} averages all requests after conversion within a trajectory and then averages over trajectories. Both include the fixed system prompt and tool definitions and are counted with each model's own tokenizer.

\begin{table}[htbp]
  \centering
  \small
  \setlength{\tabcolsep}{3pt}
  \begin{tabular}{@{}llrrr@{}}
    \toprule
    \textbf{Model} & \textbf{Condition} & \textbf{First} & \textbf{Mean} & \textbf{vs.\ Identity} \\
    \midrule
    \multicolumn{5}{@{}l}{\emph{All triggered prefixes}} \\
    Qwen    & Identity       & 5,478 & 5,984 & \\
            & Object-centric & 8,746 & 9,276 & $+55\%$ \\
            & State-centric  & 7,340 & 7,875 & $+32\%$ \\
    Muse    & Identity       & 5,683 & 6,053 & \\
            & Object-centric & 8,507 & 8,896 & $+47\%$ \\
            & State-centric  & 7,099 & 7,489 & $+24\%$ \\
    GPT-4.1 & Identity           & 3,587 & -- & \\
            & Object-centric     & 6,599 & -- & $+84\%$ \\
            & Dependency-centric & 4,367 & -- & $+22\%$ \\
    \midrule
    \multicolumn{5}{@{}l}{\emph{Mixed-tool prefixes, rerun}} \\
    Qwen    & Identity       & 5,691 & 5,874 & \\
            & Object-centric & 8,989 & 9,191 & $+56\%$ \\
            & State-centric  & 7,809 & 8,044 & $+37\%$ \\
    Muse    & Identity       & 5,961 & 6,078 & \\
            & Object-centric & 8,711 & 8,853 & $+46\%$ \\
            & State-centric  & 7,588 & 7,729 & $+27\%$ \\
    \bottomrule
  \end{tabular}
  \caption{Mean input tokens per request after conversion. \emph{vs.\ Identity}: relative increase of the mean input over the original history (of the first-request input for GPT-4.1, whose per-request mean was not recorded in this form).}
  \label{tab:appendix-tokens}
\end{table}

Because the fixed prompt and tool definitions are included, these ratios understate the growth of the history itself. For GPT-4.1, whose records separate the history from the fixed part, the history in the first request grows from 1,136 tokens to 4,206 with the object-centric graph and to 1,688 with the dependency-centric graph.

\subsection{Differences Across Models and Histories}
\label{sec:appendix-adaptation}

Table~\ref{tab:appendix-strata} splits the runs of Table~\ref{tab:conversion} by whether the prefix contains mixed-tool history. The rows for filesystem-only prefixes are obtained by subtracting the mixed-tool subgroup from all triggered prefixes, and we report them without intervals.

\begin{table}[htbp]
  \centering
  \small
  \setlength{\tabcolsep}{3pt}
  \begin{tabular}{@{}llccc@{}}
    \toprule
    \textbf{Model} & \textbf{Prefixes} & \textbf{Identity} & \textbf{Object} & \textbf{State} \\
    \midrule
    Qwen & filesystem-only ($n{=}336$) & 36.3 & 39.9 & 38.4 \\
         & mixed-tool ($n{=}81$)       & 60.5 & 51.9 & 48.1 \\
    Muse & filesystem-only ($n{=}343$) & 35.0 & 33.5 & 34.7 \\
         & mixed-tool ($n{=}95$)       & 49.5 & 50.5 & 54.7 \\
    \bottomrule
  \end{tabular}
  \caption{Success rate (\%) by prefix content for the runs of Table~\ref{tab:conversion}.}
  \label{tab:appendix-strata}
\end{table}

The two models respond to the graphs in opposite ways. Qwen does slightly better with both graphs on filesystem-only prefixes but clearly worse on mixed-tool prefixes; Muse is nearly unchanged on filesystem-only prefixes and better on mixed-tool prefixes. Mixed-tool histories are where the converters add the most interpreted structure, since entities from several tools are mapped onto objects, facts, and snapshots, and this is where the models diverge. The models also differ in how they act after conversion. In the mixed-tool rerun, Qwen issues on average 1.84 tool calls after the compaction point with the original history, but 2.47 with the object-centric graph and 3.01 with the state-centric graph, whereas Muse issues 1.28, 1.21, and 1.34. These observations are descriptive: the subgroup is small, and we have not tested what causes the difference.

%% file: sections/appendix-editing-results.tex
\section{Supplementary Editing Results}
\label{sec:appendix-editing-results}

\subsection{Fixed-Point Pilot and First-Pass Training}
\label{sec:appendix-pilot-details}

\paragraph{Fixed-point editing pilot.}
We completed 1,008 continuations: 12 held-out BFCL task conditions from filesystem, vehicle, trading, and travel, with three repetitions for each of 28 arms. The arms comprise Identity, three unedited graphs, and eight editing or compaction methods at three requested retention levels. All arms for a task start from the same archived GPT-5.1 prefix and replayed environment. The archived point precedes the second-to-last executed tool call, or the last call when the earlier point has at most 1,000 tool-history tokens. The executor is GPT-5.1 with reasoning disabled, a 16,384-token output limit, and single-tool responses. The continuation permits up to ten times the reference suffix's tool-call count. Repetition indices identify runs; they do not guarantee reproducible outputs from the application programming interface (API). Every planned continuation has an official score; failures remain in the denominator.

The Oracle produces one edit path per graph. For each requested retention, we select the graph along the edit trajectory whose memory-retention ratio is closest to that target, breaking ties in favor of the earlier graph without consulting continuation outcomes. The risk-model policy is evaluated the same way. We compare against an ACON transferred-guideline adaptation and observation masking. The former applies a fixed summarization guideline once at the common boundary; it does not reproduce ACON's prompt optimization, recurrent triggering, or distillation. The latter replaces older observations with placeholders while retaining calls and the latest observation. Neither baseline receives future information.

\paragraph{Completed first-pass models.}
For the fixed-point pilot, we trained separate rank-8 LoRA adapters on the attention query and value (Q/V) projections, with scalar heads, using Qwen3-4B-Instruct-2507. The three models use the same 32 training task families. The object-, state-, and dependency-centric models receive 206, 118, and 118 trainable editing decisions, respectively. This first pass uses one epoch, learning rate $10^{-4}$, and at most three deterministically sampled negative candidates per decision. Its checkpoint is the fixed final epoch; it therefore differs from the all-candidate, validation-selected training protocol in Section~\ref{sec:risk-model}.

\begin{table}[htbp]
\centering\small
\setlength{\tabcolsep}{3pt}
\begin{tabular}{@{}lrrrr@{}}
\toprule
Graph & $n$ & Risk model & Uniform & Smallest \\
\midrule
Object & 95 & 13.68 & 6.33 & 7.37 \\
State & 66 & 10.61 & 11.37 & 16.67 \\
Dependency & 72 & 16.67 & 8.93 & 33.33 \\
\bottomrule
\end{tabular}
\caption{First-pass validation agreement with the Oracle (\%). Only decisions with at least two candidates are included. Uniform is expected agreement under random choice; Smallest selects the candidate with the smallest serialized memory. These are operation-choice metrics, not task success rates.}
\label{tab:risk-agreement-pilot}
\end{table}

The object-centric model exceeds both simple references on Oracle agreement, while the state- and dependency-centric models trail the smallest-memory reference (Table~\ref{tab:risk-agreement-pilot}). In downstream continuations, the learned object-centric policy succeeds in 12--14/36, the state-centric policy in 9--11/36, and the dependency-centric policy in 9--10/36 (Table~\ref{tab:edit-pilot}). The completed pilot thus shows limited transfer of Oracle choices, rather than demonstrating that all three risk models can reliably preserve task completion. An unselected candidate can still be useful: the labels express one Oracle preference and do not measure the outcomes of all alternative edits.

\subsection{Completed GPT-4.1 Study}

Figures~\ref{fig:ruqi-cost-success}--\ref{fig:ruqi-threshold-replay} and Table~\ref{tab:rule-supervised-matched} use the completed study with Qwen2.5-1.5B risk models and a GPT-4.1 executor. Both graph policies train on 120 BFCL families. State-centric training contains 5,301 decisions and 52,324 candidates; dependency-centric training contains 11,239 decisions and 436,522 candidates. Frozen domain-specific Oracle rules supply the labels. Both models use all candidates and the prespecified final checkpoint of one training epoch, without validation-based selection. These details distinguish this study from the strong-model-supervised fixed-point pilot.

The common 38-question comparison excludes questions 10 and 82. The state-centric policy completed all 40 intended tests. The larger dependency-centric run scored 39; question 10 reached a deadline and remained unscored, whereas question 82 completed in that run. The published matched subset is retained here unchanged. It must not be interpreted as the full intended test set. Historical Identity allows parallel tool calls, whereas graph policies use single-tool responses. Teacher rules and candidate construction also differ across the two graph pipelines. The comparisons describe the completed systems and do not isolate graph representation as their only difference.

Executor tokens include cumulative input and output across the whole task, including failed tasks. They exclude local risk-model computation. This is a different quantity from the post-compaction mean input per request reported for the fixed-point pilot. The studies are reported separately rather than pooled.

\begin{table}[!t]
\centering\small
\setlength{\tabcolsep}{3pt}
\begin{tabular}{@{}lrrr@{}}
\toprule
Method & Success & \shortstack{Executor\\tokens} & Saved \\
\midrule
Historical Identity & 25/38 & 2,632,888 & -- \\
State + risk model & 27/38 & 1,753,420 & 33.4\% \\
Dependency + risk model & 22/38 & 1,611,599 & 38.8\% \\
\bottomrule
\end{tabular}
\caption{Matched 38-question results. Tokens count cumulative executor input and output, including failures, but exclude risk-model scoring. Cohort and protocol differences: Appendix~\ref{sec:appendix-editing-results}.}
\label{tab:rule-supervised-matched}
\end{table}

\subsection{Graph Compression and Executor Token Savings}

\begin{figure*}[!tbp]
\centering
\includegraphics[width=\textwidth]{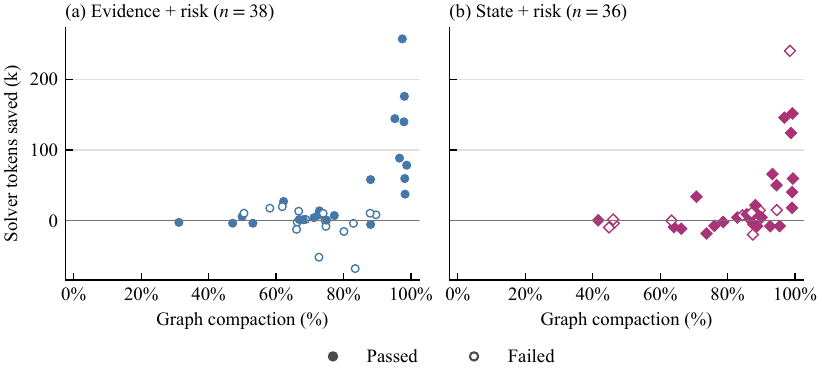}
\caption{Per-question graph compression and executor tokens saved relative to historical Identity. Filled markers indicate successful edited-policy runs; open markers indicate failures. The original figure labels State and Evidence denote the state-centric and dependency-centric graphs, respectively; the original solver-token axis measures executor tokens. The State panel includes only the 36 questions with a defined graph-token removal fraction; the task-outcome comparison still uses 38. Graph compression and executor token savings use different denominators.}
\label{fig:ruqi-compaction-savings}
\end{figure*}

Figure~\ref{fig:ruqi-compaction-savings} compares graph compression with realized executor token savings for individual questions. Graph compression here means the fraction of graph tokens removed, aggregated over recorded requests; it is not the memory-retention ratio relative to original tool history used in Table~\ref{tab:edit-pilot}. Large graph reductions can accompany small or negative executor token savings because the latter also depend on the continuation's requests and outputs. The plot is descriptive and does not establish a causal effect of a particular edit.

\subsection{Offline Score-Threshold Replay}

\begin{figure*}[!tbp]
\centering
\includegraphics[width=\textwidth]{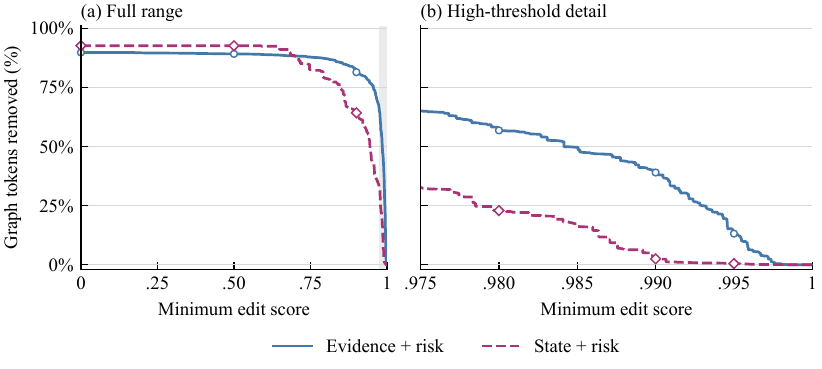}
\caption{Offline replay of minimum-score stopping thresholds on the published 38-question edit logs. The right panel enlarges the high-score region. The vertical axis is graph tokens removed, not success rate. New executor evaluations would be required to measure the cost--success trade-off of deploying each threshold.}
\label{fig:ruqi-threshold-replay}
\end{figure*}

Figure~\ref{fig:ruqi-threshold-replay} replays logged edit sequences under different minimum edit scores. At each recorded request, replay accepts the existing edits until the first score below the threshold, then retains the graph at that point. It does not generate alternative candidates, recompute scores on alternative paths, or rerun the executor. The curves show how much of the logged compression survives this stopping rule, not task success at each threshold. Scores are Oracle-preference predictions, not calibrated task-completion probabilities.

